\documentclass[10pt,twocolumn,letterpaper]{article}
\usepackage[pagenumbers]{cvpr} 
\usepackage{cuted} 
\usepackage{currfile} 
\usepackage{caption} 
\usepackage{multirow}
\usepackage{colortbl}
\ifdefined\SeenTwoKnownMainDocument
\else
\usepackage{tikz}
\usepackage{tcolorbox}
\fi

\definecolor{bpNavy}{HTML}{1B365D}
\definecolor{bpSky}{HTML}{5B9BD5}
\definecolor{bpSlate}{HTML}{6C7A89}
\definecolor{bpGrey}{HTML}{F2F4F7}
\definecolor{bpBlue1}{HTML}{EDF3FA}
\definecolor{bpBlue2}{HTML}{DAE7F5}
\definecolor{bpBlue3}{HTML}{C2D8EE}
\definecolor{bpBlue4}{HTML}{A6C6E5}
\definecolor{bpBlue5}{HTML}{89B3DC}
\definecolor{bpRed1}{HTML}{F9EBEA}
\definecolor{bpRed2}{HTML}{F2D7D5}
\definecolor{bpRed3}{HTML}{E6B0AA}

\newcommand{\cmark}{\checkmark}
\newcommand{\xmark}{$\times$}
\newcommand{\ours}{Seen2Known\xspace}

\newcommand{\sense}{SENSE\xspace}
\newcommand{\RK}{R_{\mathrm{K}}}
\newcommand{\PK}{P_{\mathrm{K}}}
\newcommand{\RV}{R_{\mathrm{V}}}
\newcommand{\PV}{P_{\mathrm{V}}}

\tcbuselibrary{breakable}
\usepackage{placeins}
\usepackage{adjustbox}
\usepackage{needspace}
\usepackage{float}
\usepackage{longtable}
\usepackage{microtype}
\definecolor{cvprblue}{rgb}{0.21,0.49,0.74}
\usepackage[pagebackref,breaklinks,colorlinks,allcolors=cvprblue]{hyperref}
\def\confName{CVPR}
\def\confYear{2027}
\title{Seen2Known: Can MLLMs Articulate What Videos Convey Beyond the Pixels?}
\author{
Yizhuo Jia$^{\ast\dagger}$ \quad
Zhenkun Gao$^{1\ast}$ \quad
Xinzhi Zhang$^{2\ast}$ \quad
Juncheng Zhou$^{3}$ \quad
Yuxiang Shen$^{4}$ \\
Xinlong Chen$^{5}$ \quad
Yiyan Ji$^{\dagger}$ \quad
Jiafu Tang$^{\dagger}$ \quad
Kunquan Li$^{6}$ \quad
Zexuan Yan$^{7}$ \\
Tengfei Liu$^{8}$ \quad
Yang Shi$^{8}$ \quad
Jingyun Hua$^{9}$ \quad
Yuanxing Zhang$^{9\ddagger}$ 
}
\makeatletter
\def\@maketitle{
   \newpage
   \null
   \vskip .12in
   \begin{center}
      {\Large \bf \@title \par}
      \vspace*{8pt}{
        \large
        \lineskip .5em
        \begin{tabular}[t]{c}
          \@author
        \end{tabular}
        \par
      }
      \vskip .3em
      \vspace*{4pt}
   \end{center}
}
\makeatother
\renewcommand{\maketitlesupplementary}{%
\begin{center}\Large\textbf{\thetitle}\\[0.5em]Supplementary Material\end{center}\vspace{0.5em}}
\begin{document}
\maketitle
\begin{strip}
\vspace{-1.6em}
\centering
\includegraphics[width=0.92\textwidth]{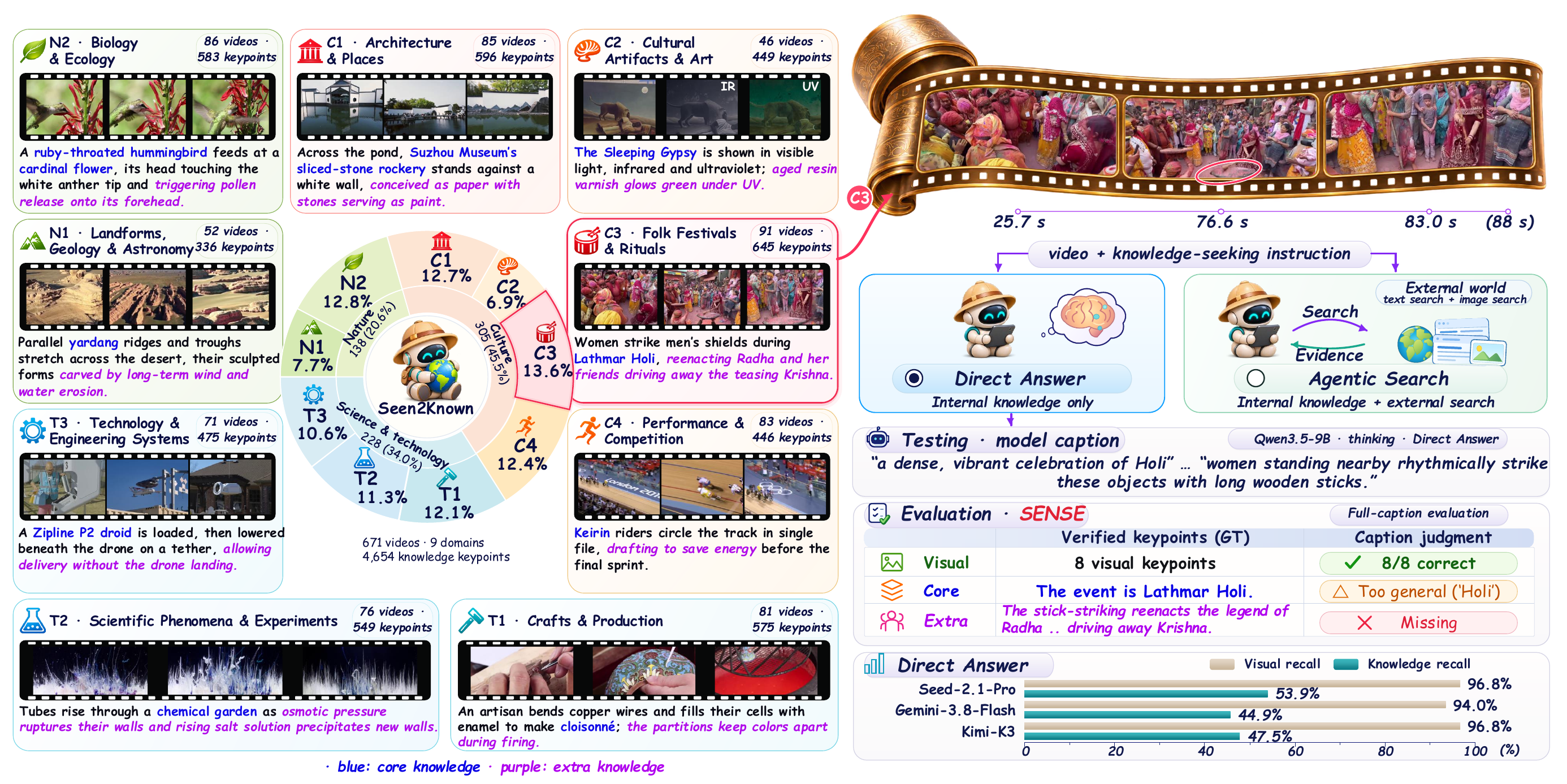}
\vspace{3pt}
\captionsetup{hypcap=false}
\captionof{figure}{\textbf{Seeing is not knowing what a video conveys.} Left: \ours spans 671 videos from diverse settings and 4,654 knowledge keypoints across nine domains, where specific identities and contextual explanations connect visible content to world knowledge. Right: under direct inference or agentic search, an MLLM caption can cover visible actions accurately while missing or generalizing the event's specific identity and the legend it reenacts; \sense evaluates knowledge expression separately from visual coverage on the same text.}
\captionsetup{hypcap=true}
\label{fig:teaser}%
\vspace{-0.8em}
\end{strip}

\begingroup
\renewcommand{\thefootnote}{}
\makeatletter
\@ifundefined{H@@footnotetext}{}{\let\@footnotetext\H@@footnotetext}
\long\def\@makefntext#1{\noindent #1}
\makeatother
\footnotetext{\raggedright\footnotesize
\textsuperscript{1}ECNU\quad \textsuperscript{2}SCUT\quad \textsuperscript{3}NKU\quad \textsuperscript{4}USTC\quad \textsuperscript{5}CASIA \\
\textsuperscript{6}XMU\quad \textsuperscript{7}SJTU\quad \textsuperscript{8}PKU\quad \textsuperscript{9}Kling~Team\\[2pt]
$^{\ast}$These authors contributed equally.\quad $^{\ddagger}$Corresponding author.\\
$^{\dagger}$Yizhuo Jia, Yiyan Ji, and Jiafu Tang did this work as Kling~Team interns.}
\endgroup
\begin{abstract}
Multimodal large language models (MLLMs) now describe videos in fine detail, and visual captioning benchmarks assess whether these captions cover visible content completely and faithfully. Covering visible content, however, is only part of understanding a video, which also requires grasping what it conveys through world knowledge beyond the pixels. In many real-world scenes, without such knowledge, even a visually accurate caption cannot tell what is happening or why. To this end, we introduce Seen2Known, a knowledge-grounded video captioning benchmark of 671 knowledge-intensive videos across nine domains that tests whether captions identify and explain what is seen. Through necessity screening, verification against sources and video frames, and human review at every stage, we construct 4,654 reference knowledge keypoints spanning specific identities and contextual explanations, alongside 5,922 de-named visual keypoints. Our evaluation protocol, SENSE (Scene-grounded Evaluation of Necessary Subjects and Explanations), assesses reference knowledge coverage, accuracy, and identification specificity separately from coarse visual coverage on the same caption, while characterizing knowledge expressed beyond the reference scope. Under direct inference, leading proprietary models achieve 92.4--96.8\% coarse visual recall, yet reference knowledge recall reaches at most 53.9\%. Reasoning and external search improve coverage but leave substantial knowledge omissions. Seen2Known provides a testbed for advancing MLLMs from describing what is seen to articulating what a video conveys.\\
Project page:~\href{https://github.com/yizzz927/Seen2known}{https://github.com/yizzz927/Seen2known}.
\end{abstract}

\section{Introduction}
\label{sec:intro}

Video captioning turns continuous frames into language for understanding, retrieval, and generation~\cite{krishna2017dense,chen2024sharegpt4video,yang2024vript,chen2026capricorn}. Recent benchmarks measure how faithfully captions cover visible subjects, actions, and events~\cite{wang2024tarsier,xu2024carebench,chai2025auroracap,liu2025capability}. Yet visually detailed captions can leave essential information unstated: what the subjects and events specifically are, how a process works, or what an interaction signifies. Expressing this world knowledge connects visible actions to their meaning and provides semantic context for retrieving videos, answering questions, and reasoning about the subjects and events shown in the footage.

In the Barsana video shown in Figure~\ref{fig:teaser}, an evaluated multimodal large language model (MLLM) accurately describes women striking shields held overhead by kneeling men. The caption omits the festival's identity, Lathmar Holi, and the legend of Radha and her companions driving away Krishna that explains the interaction. Naming the festival and explaining this association connects the participants' movements to the ritual they enact, allowing the caption to convey the cultural meaning of this interaction.

This example motivates open-domain knowledge-grounded video captioning: integrating the knowledge needed to identify and explain the main video content across domains. As shown in Table~\ref{tab:compare}, existing benchmarks address complementary aspects of description and knowledge use: visual captioning benchmarks primarily assess coverage of visible content and faithfulness; benchmarks for question answering and video research target a given query or objective~\cite{marino2019okvqa,liu2026videodr}; and prior knowledge-grounded captioning explores entity identification and contextual knowledge within specific domains~\cite{cheng2023knowcap,qi2023goal}. Unlike tasks with a specified query, open-domain knowledge-grounded captioning requires models to select and express identities and explanations relevant to the depicted scene under a shared instruction asking for visible content and relevant world knowledge about the depicted subjects and events.

This evaluation requires a reference for which knowledge belongs in a caption and how it should be assessed. First, selecting necessary knowledge means identifying facts that clarify the main subjects and events. The Radha and Krishna legend explains the interaction, whereas Barsana's annual visitor count adds background without clarifying what happens in the video. Second, verifying accuracy requires reliable evidence and correspondence to the depicted subject: a correct fact about a similar ritual cannot explain this one. Third, evaluating knowledge expression requires accepting paraphrases while distinguishing specific identification, generic categories, errors, and omissions when models describe the same content with different wording and levels of detail.

To address these challenges, we introduce \ours, a benchmark of 671 videos across nine domains, with \sense (\textbf{S}cene-grounded \textbf{E}valuation of \textbf{N}ecessary \textbf{S}ubjects and \textbf{E}xplanations). Starting from the main subjects and events, our construction pipeline selects necessary knowledge and verifies answers against sources and frames, with human review at every stage. Using only text, SENSE Judge separately assesses reference knowledge accuracy and specificity, coarse visual coverage, and knowledge beyond the references in each caption.

Across 27 configurations using direct inference and 14 using agentic search, MLLMs describe main visible content reliably but often use generic categories and omit explanations. Targeted question answering (QA) elicits knowledge absent from captions, revealing a gap between answering specified questions and selecting knowledge for a caption. Reasoning, search, and length controls further characterize knowledge expression across these different settings.

Our contributions are:
\begin{itemize}
    \item \textbf{Task and benchmark.} \ours evaluates how models convey video content through knowledge-grounded captions across nine domains, encompassing specific identities and explanations of the depicted subjects, events, and processes.
    \item \textbf{Reference construction and evaluation.} We construct knowledge references through source verification and human review, and introduce \sense to assess knowledge accuracy, identification specificity, coarse visual coverage, and the scope of knowledge beyond the references.
    \item \textbf{Empirical analysis.} We identify generic identities and omitted explanations as distinct gaps, and use targeted QA probing to compare explicit answers with knowledge expressed in captions. We further analyze how reasoning, search, and caption length affect knowledge coverage, including whether previously correct content is retained.
\end{itemize}

\begin{table*}[t]
\centering\footnotesize
\newcommand{\cmpyes}{\textcolor[HTML]{009E73}{\cmark}}
\newcommand{\cmpno}{\textcolor[HTML]{C43B2B}{\xmark}}
\newcommand{\cmppart}{\textcolor[HTML]{A65E32}{Partial}}
\newcommand{\cmpnr}{\textcolor[HTML]{888888}{NR}}
\newcommand{\cmpna}{\textcolor[HTML]{888888}{--}}
\renewcommand{\arraystretch}{1.04}
\caption{\textbf{Seen2Known combines references selected through necessity screening with separate visual and knowledge evaluation.} Counts refer to full caption datasets or QA/research evaluation tasks. Know.: identity/external knowledge; Nec.: necessity screening; Sep.\ V/K: separate visual/knowledge scores for one caption; Search: evaluation with search. \cmpyes: included; \cmpno: outside protocol; \cmppart: limited/different; \cmpnr: not reported; \cmpna: inapplicable. Partial V/K denotes separate dimensions (CAPability) or entity plus conventional caption metrics (KnowCap, VIEWS).}
\label{tab:compare}
\newcommand{\skcmprows}{%
\toprule
 & \multicolumn{4}{c}{\textbf{Dataset}} & \multicolumn{4}{c}{\textbf{Reference and evaluation}} \\
\cmidrule(lr){2-5}\cmidrule(lr){6-9}
\textbf{Benchmark} & \textbf{Input} & \textbf{\#Samples} & \textbf{Mean dur.} & \textbf{Scope} & \textbf{Know.} & \textbf{Nec.} & \textbf{Sep.\ V/K} & \textbf{Search} \\
\midrule
\multicolumn{9}{l}{Visual captioning} \\
DREAM-1K~\cite{wang2024tarsier} & Video & 1,000 & 8.9\,s & 5 source types & \cmpno & \cmpnr & \cmpno & \cmpno \\
CaReBench~\cite{xu2024carebench} & Video & 1,000 & 14.35\,s & Human actions & \cmpno & \cmpnr & \cmpno & \cmpno \\
CAPability~\cite{liu2025capability} & Image/Video & $\sim$11K & \cmpnr & 12 dimensions & \cmpyes & \cmpnr & \cmppart & \cmpno \\
CapRiCorn-1K~\cite{chen2026capricorn} & Video & 1,000 & 252\,s & Diverse scenes & \cmpno & \cmpnr & \cmpno & \cmpno \\
CLIP-CC-Bench~\cite{ali2026clipcc} & Video & 200 & $\sim$90\,s & Films and series & \cmpno & \cmpnr & \cmpno & \cmpno \\
\midrule
\multicolumn{9}{l}{Knowledge-aware captioning} \\
KnowCap~\cite{cheng2023knowcap} & Image & 1,424 & \cmpna & 4 entity types & \cmpyes & \cmpnr & \cmppart & \cmpno \\
VIEWS~\cite{ayyubi2023views} & Video & $\sim$144K & 148.9\,s & News & \cmpyes & \cmpnr & \cmppart & \cmpno \\
GOAL~\cite{qi2023goal} & Video & $\sim$8.9K & 10.31\,s & Soccer & \cmpyes & \cmpnr & \cmpno & \cmpno \\
NBA-Identity~\cite{xi2025llmiavc} & Video & 9,726 & \cmpnr & Basketball & \cmpyes & \cmpnr & \cmpno & \cmpno \\
\midrule
\multicolumn{9}{l}{QA and deep research} \\
MMSearch~\cite{jiang2024mmsearch} & Image & 300 & \cmpna & 14 subfields & \cmpyes & \cmpnr & \cmpna & \cmpyes \\
VDR-Bench~\cite{zeng2026vdrbench} & Image & 2,000 & \cmpna & 10 domains & \cmpyes & \cmpnr & \cmpna & \cmpyes \\
VideoDR~\cite{liu2026videodr} & Video & 500 & \cmpnr & 6 domains & \cmpyes & \cmpnr & \cmpna & \cmpyes \\
Video-BrowseComp~\cite{liang2025videobrowser} & Retrieved video & 660 & \cmpnr & 8 genres & \cmppart & \cmpnr & \cmpna & \cmpyes \\
OmniDR-Bench~\cite{meng2026omnidr} & Video & 50 & \cmpnr & 19 subcategories & \cmpyes & \cmpnr & \cmpna & \cmpyes \\
\midrule
\rowcolor{gray!10}\textbf{\ours (ours)} & Video & \textbf{671} & 57.8\,s & 9 domains & \cmpyes & \cmpyes & \cmpyes & \cmpyes \\
\bottomrule
}
\sbox0{\setlength{\tabcolsep}{0pt}\begin{tabular}{lcrrlcccc}\skcmprows\end{tabular}}
\setlength{\tabcolsep}{\dimexpr(\linewidth-\wd0)/18\relax}
\begin{tabular}{lcrrlcccc}
\skcmprows
\end{tabular}
\end{table*}

\section{Related Work}
\label{sec:related}
\paragraph{Video captioning evaluation.}
Caption evaluation has progressed from lexical and semantic similarity~\cite{papineni2002bleu,banerjee2005meteor,vedantam2015cider,anderson2016spice,zhang2020bertscore} toward visual alignment, specificity, and interpretable scoring~\cite{hessel2021clipscore,lee2024fleur,chen2025specs}. Increasingly detailed descriptions~\cite{krishna2017dense,chen2024sharegpt4video,yang2024vript,chai2025auroracap} have motivated references for event coverage, spatial and temporal content, and entity consistency~\cite{wang2024tarsier,yuan2025tarsier2,xu2024carebench,chen2026capricorn,ali2026clipcc}. CAPability~\cite{liu2025capability} also evaluates character identification and contrasts performance on question answering with what models express in captions, making it particularly relevant to knowledge expression. Evaluation using scene graphs~\cite{lu2024comprecap}, hallucination detection~\cite{rohrbach2018chair,li2023pope,wang2023amber,wang2024videohallucer,li2025vidhalluc,choong2026vidhal}, and scoring based on atomic facts or levels of specificity~\cite{min2023factscore,wei2024safe,yona2024granola} provide further tools for assessing coverage and correctness. \ours selects references for identifying or explaining the main depicted content and evaluates knowledge expression separately from visual coverage.

\paragraph{Knowledge in question answering and deep research.}
General video benchmarks assess perception and reasoning~\cite{li2024mvbench,fu2025videomme,wu2024longvideobench,hong2025motionbench}. TPRU~\cite{gao2026tpru} tests temporal reasoning through frame reordering and prediction. Knowledge-intensive benchmarks extend evaluation to commonsense, named entities, and entity properties~\cite{marino2019okvqa,schwenk2022aokvqa,shah2019kvqa,chen2023infoseek,mensink2023encyclopedic,zhou2026worldvqa}, including contextual and acquired knowledge in videos~\cite{garcia2020knowit,jiang2025vknowu,hu2026videommmu}. Retrieval-augmented systems access multimodal memories~\cite{hu2023reveal}, while agents that search the web gather evidence for image and video questions~\cite{jiang2024mmsearch,zeng2026vdrbench,liu2026videodr,liang2025videobrowser}. VideoSearcher~\cite{gao2026videosearcher} combines temporal localization, spatial focusing, and multimodal search for video question answering; OmniDR-Bench~\cite{meng2026omnidr} evaluates research reports about videos. These tasks evaluate external knowledge use through answers or reports. A question specifies the entity or property to resolve, while a research objective guides evidence collection. Captioning requires selecting facts that identify or explain the depicted subjects and events, then incorporating them into a coherent description of visible content. Under a shared instruction, we compare captioning with and without search to assess its effects on identity and explanation coverage.

\paragraph{Knowledge in captioning.}
KnowCap~\cite{cheng2023knowcap} incorporates entity knowledge into image captions, and VIEWS~\cite{ayyubi2023views} brings entities and context into descriptions of news videos. GOAL~\cite{qi2023goal} introduces knowledge-grounded video captioning for soccer commentary, while NBA-Identity~\cite{xi2025llmiavc} focuses on player identification in basketball. These works connect depicted content to specific entities and contextual knowledge within established domains. Open-domain videos broaden these knowledge requirements to diverse cultural practices, natural phenomena, and technical processes. \ours extends this direction across nine domains, using a shared protocol to select and verify knowledge that identifies and explains the main video content.

\section{\ours}
\label{sec:seen2known}

\begin{figure*}[t]
\centering
\includegraphics[width=\textwidth]{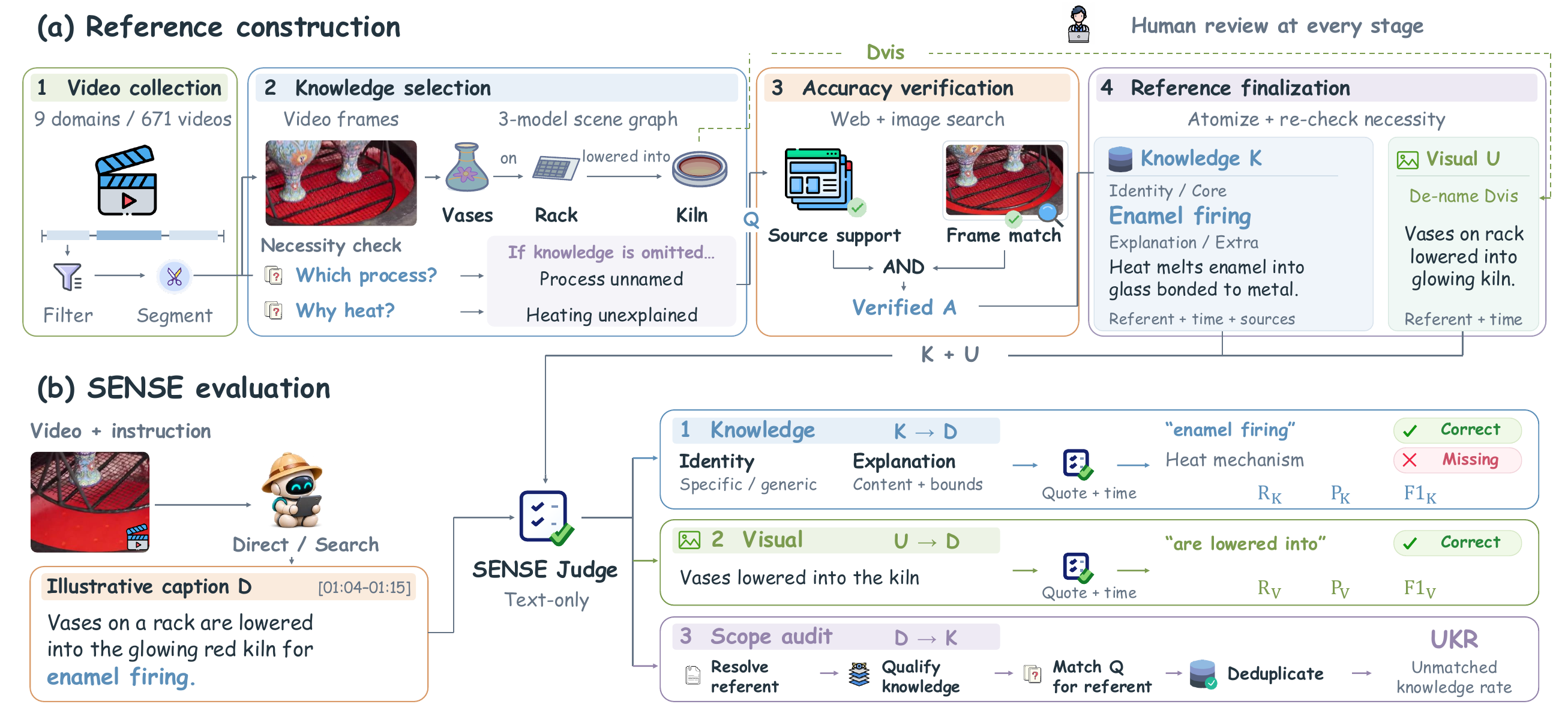}
\captionsetup{hypcap=false}
\captionof{figure}{\textbf{Human review supports separate knowledge, visual, and scope evaluation.} \textbf{(a)} Four construction stages produce knowledge references $\mathcal{K}$ and coarse visual references $\mathcal{U}$ under human review at every stage. \textbf{(b)} Three passes using only text evaluate a caption $D$: tiered knowledge accuracy and specificity, coarse visual coverage, and unmatched knowledge scope. Knowledge and visual verdicts undergo quotation and temporal checks; the scope audit resolves referents, qualifies statements, matches questions, and removes duplicates.}
\captionsetup{hypcap=true}
\label{fig:pipeline}
\end{figure*}

\subsection{Task Formulation}
\label{sec:task}
We evaluate open-domain knowledge-grounded video captioning~\cite{qi2023goal}: describing the visible content while integrating world knowledge that identifies or explains the depicted subjects, events, and processes. Given a video $V$ and a shared knowledge-seeking instruction $\mathcal{I}$, a model produces a timestamped caption $D$. The caption combines visible appearance and actions with specific identities and relevant mechanisms, functions, or cultural meanings to convey what is happening in the video. All videos share this instruction; models choose their own temporal spans.

\subsection{Benchmark Construction}
\label{sec:collection}
\label{sec:benchmark}
\label{sec:necessity}
As shown in Figure~\ref{fig:pipeline}(a), we construct \ours through four stages: video collection, knowledge selection, accuracy verification, and reference finalization. We combine model assistance with human review throughout construction. Models generate candidates and retrieve evidence; annotators review and revise each item for necessity, source support, and correspondence to the depicted content.

\paragraph{Video collection.}
We collect videos across nine domains, selecting clips with clearly depicted subjects and events and sufficient visual context to support knowledge-grounded descriptions. Human reviewers watch every candidate video and proposed event segment, refine boundaries, and select clips that meet these criteria while limiting topic repetition.

\paragraph{Knowledge selection.}
Three MLLMs use visual observations checked against frames to construct a merged spatio-temporal scene graph~\cite{ji2020actiongenome} of entities, whole--part links, and visible actions or changes. Entity questions address identities, roles, functions, and distinguishing attributes; activity and process questions address types, causes, mechanisms, and meanings. The graph also guides visual drafts $D_{\mathrm{vis}}$. Each question includes a counterfactual deletion rationale specifying which subject would remain generically identified or which event would lack an explanation if the knowledge were omitted. Human reviewers inspect the keyframes, scene graphs, and deletion rationales to keep, rewrite, merge, or delete each candidate question under the admission criteria below, removing purely descriptive items and those outside the task scope and manually adding missed core identities for featured subjects.

Candidate selection and reference finalization follow the same admission criteria: knowledge must specifically identify or explain a depicted subject, event, or process, correspond to the depicted referent at the depicted granularity, and pass necessity screening and source verification. Identity evidence comes from visual features, visible text, or retrieval using frames, rather than uploader metadata alone.

\paragraph{Accuracy verification.}
\label{sec:verification}
An automated retrieval pipeline queries web and reverse-image search on segment anchor frames, records sources and supporting snippets, and performs a dual check: whether the source supports the answer and whether the answer corresponds to the exact object or event in the frames~\cite{xi2025llmiavc}. Human reviewers check every candidate answer against its supporting sources and the corresponding video frames. When needed, reviewers conduct their own searches and verification to resolve missing evidence, conflicting claims, and matches to similar objects. Each verified answer records its sources and depicted referent, preserving the correspondence between knowledge, evidence, and video content.

\begin{figure}[t]
\centering
\includegraphics[width=\linewidth]{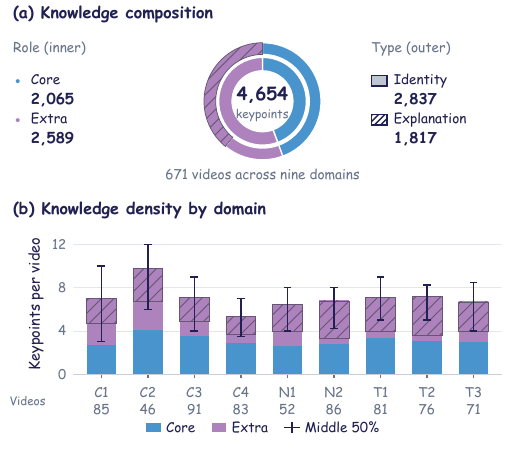}
\caption{\textbf{Knowledge composition and density across nine domains.} Blue/purple denotes Core/Extra; solid/hatched fill denotes Identity/Explanation. (a) Total keypoint composition by role (inner ring) and type within each role (outer ring). (b) Bars show mean keypoints per video, split into Core identity, Extra identity, and Extra explanation; whiskers span the middle 50\% of per-video totals. Domain codes follow Figure~\ref{fig:teaser}, with video counts below.}
\label{fig:stats}
\end{figure}

\paragraph{Reference finalization.}
\label{sec:qc}
\label{sec:stats}
Verified answers are decomposed into atomic knowledge keypoints $\mathcal{K}$~\cite{min2023factscore} and checked against the same admission criteria. Reviewers remove purely descriptive items and those outside the task scope, merge repeated propositions, split compound statements, and refine explanations using the verified sources. For each keypoint $k\in\mathcal{K}$, we check its depicted referent $r_k$, valid temporal intervals $S_k$, and supporting sources. Identity keypoints specify what a subject or event is; explanation keypoints describe its cause, mechanism, function, or meaning. By narrative role, Core keypoints ($\mathcal{K}_{\mathrm{core}}$) identify the main subjects and events, while Extra keypoints ($\mathcal{K}_{\mathrm{extra}}$) provide supporting identities or contextual explanations. Both groups pass the same necessity screening. Identity references include specificity ladders~\cite{yona2024granola}; explanation references specify required content and negative boundaries.

We also construct coarse visual keypoints $\mathcal{U}$ from the drafts $D_{\mathrm{vis}}$ checked against frames, focusing on the main depicted subjects and events and aligning them with the knowledge referents. Following the distinction between visual description and knowledge-grounded commentary~\cite{qi2023goal}, these keypoints retain visible appearance and actions while removing proper names and domain terms~\cite{ali2026clipcc}. This provides a separate reference for visual coverage alongside knowledge expression. Reviewers inspect every knowledge and visual keypoint. Recorded human post-processing changes affect at least 3,625 of the 4,654 knowledge keypoints (77.9\%). \ours comprises 671 videos with 10,576 reference keypoints reviewed by annotators: 4,654 knowledge and 5,922 visual keypoints, as shown in Figure~\ref{fig:stats}. The supplement details annotation guidelines, screening outcomes, and quality control.

\subsection{Evaluation Protocol: SENSE Judge}
\label{sec:autokq}
\label{sec:verdicts}
\sense evaluates the knowledge expressed in a caption, its coverage of visible content, and the scope of additional knowledge. As shown in Figure~\ref{fig:pipeline}(b), SENSE Judge evaluates a timestamped caption $D$ in three passes using only text, with DeepSeek-V4-Pro as the fixed large language model (LLM). Knowledge and visual judgments other than Missing require supporting caption quotations and temporal correspondence; the scope pass resolves referents, matches questions, and deduplicates information. Judge settings and rules for verifying evidence are detailed in the supplement.

\paragraph{Pass 1: Tiered knowledge evaluation ($\mathcal{K}\rightarrow D$).}
The judge assigns each reference knowledge keypoint a verdict:
\begin{equation}
y_i \in
\begin{cases}
\{\mathrm{correct},\mathrm{generic},\mathrm{incorrect},\mathrm{missing}\},
& \text{identity},\\
\{\mathrm{correct},\mathrm{incorrect},\mathrm{missing}\},
& \text{explanation},
\end{cases}
\end{equation}
where $y_i$ is the verdict for keypoint $k_i\in\mathcal{K}$ in caption $D$. An identity is correct if the caption uses an exact or acceptable name on its specificity ladder, generic if it uses a coarse category or hedges across candidates, and incorrect if it gives a wrong specific identity. Surface descriptions, omitted referents, and names attached to the wrong object are missing. An explanation is correct if it expresses the required cause, mechanism, purpose, meaning, or origin, incorrect if it gives a false or contrary explanation, and missing if the required explanation is absent.

Knowledge recall $\RK$ and precision over reference keypoints $\PK$ are
\begin{equation}
\RK=\frac{1}{|\mathcal{V}|}\sum_{v\in\mathcal{V}}\frac{C_v}{N_v},\quad
\PK=\frac{\sum_{v\in\mathcal{V}} C_v/N_v}{\sum_{v\in\mathcal{V}}(C_v+G_v+I_v)/N_v},
\end{equation}
where $\mathcal{V}$ is the evaluated video set; $C_v$, $G_v$, $I_v$, and $M_v$ count correct, generic, incorrect, and missing keypoints in video $v$; and $N_v=C_v+G_v+I_v+M_v$. Each video contributes equal total reference weight. Recall measures knowledge coverage, while precision measures the specificity and correctness of attempted reference keypoints. We report their harmonic mean as $F_1$. Subtype scores use the corresponding keypoints and videos.

\paragraph{Pass 2: Coarse visual evaluation ($\mathcal{U}\rightarrow D$).}
\label{sec:metrics}
A parallel pass evaluates the same caption against the de-named visual keypoints $\mathcal{U}$, using correct, incorrect, and missing verdicts. The visual metrics use the same video normalization as knowledge scores:
\begin{equation}
\RV=\frac{1}{|\mathcal{V}|}\sum_{v\in\mathcal{V}}\frac{C_v^{\mathrm{V}}}{N_v^{\mathrm{V}}},\qquad
\PV=\frac{\sum_{v\in\mathcal{V}} C_v^{\mathrm{V}}/N_v^{\mathrm{V}}}{\sum_{v\in\mathcal{V}}(C_v^{\mathrm{V}}+I_v^{\mathrm{V}})/N_v^{\mathrm{V}}},
\end{equation}
where $C_v^{\mathrm{V}}$, $I_v^{\mathrm{V}}$, and $M_v^{\mathrm{V}}$ count correct, incorrect, and missing visual keypoints in video $v$, and $N_v^{\mathrm{V}}=C_v^{\mathrm{V}}+I_v^{\mathrm{V}}+M_v^{\mathrm{V}}$. We report their harmonic mean as visual $F_1$.
Scoring visual content separately distinguishes coarse scene coverage from the expression of specific knowledge.

\paragraph{Pass 3: Knowledge scope audit ($D\rightarrow\mathcal{K}$).}
The scope pass examines atomic candidate statements extracted from $D$ in four steps. First, referent resolution identifies the depicted object or event addressed by each statement in context. Second, knowledge qualification applies the reference criterion of specific identification or explanation to depicted entities, activities, and processes, excluding ordinary visual descriptions and documented faithful reporting of visible text. Third, matching by question aligns each qualified statement to reference questions about the same referent. Generic, partial, or incorrect answers remain within scope when they address the same question; Pass~1 evaluates their accuracy. Fourth, deduplication merges aliases, paraphrases, and repeated information across shots.

The pooled unmatched knowledge rate (UKR) is
\begin{equation}
\mathrm{UKR}=\frac{\sum_{v\in\mathcal{V}}N_{\mathrm{unm},v}}{\sum_{v\in\mathcal{V}}(N_{\mathrm{in},v}+N_{\mathrm{unm},v})},
\end{equation}
where $N_{\mathrm{in},v}$ counts distinct reference question slots addressed in video $v$, and $N_{\mathrm{unm},v}$ counts independent unmatched knowledge units after deduplication. Ordinary descriptions, faithful screen reporting, and unresolved cases do not enter either count. UKR measures the fraction of expressed knowledge outside the frozen reference scope. Since unmatched knowledge may be correct or incorrect, we report UKR separately from knowledge $F_1$.

\section{Experiments}
\label{sec:exp}
\begin{table*}[!t]
\centering\footnotesize
\setlength{\tabcolsep}{3.2pt}
\renewcommand{\arraystretch}{1.04}
\caption{\textbf{High coarse visual coverage coexists with limited knowledge expression (\%).} Direct uses frames; search adds web and reverse-image search. Known (gray) summarizes knowledge; Core/Extra concern main/supporting content. Rec./Prec.: recall/precision; $F_1$: their harmonic mean. Seen assesses visual coverage. Within each row, blue/red Core/Extra cells are above/below Known on the same metric; shade shows difference magnitude. Knowledge and visual scores use video-normalized aggregation. Bold/underline indicate best/second within each setting. UKR reports the pooled proportion of expressed knowledge outside the reference scope, characterizing knowledge expansion rather than factual correctness. Macro UKR and coverage of outputs containing eligible knowledge appear in the supplement.}
\label{tab:main}
\newcommand{\sktablerows}{%
\toprule
 & \multicolumn{4}{>{\columncolor{gray!10}}c}{\textbf{Known (Knowledge)}} & \multicolumn{3}{c}{\textbf{Core}} & \multicolumn{3}{c}{\textbf{Extra}} & \multicolumn{3}{c}{\textbf{Seen (Visual)}} \\
\cmidrule(lr){2-5}\cmidrule(lr){6-8}\cmidrule(lr){9-11}\cmidrule(lr){12-14}
\textbf{Model} & \textbf{Rec} & \textbf{Prec} & \textbf{F1} & \textbf{UKR} & \textbf{Rec} & \textbf{Prec} & \textbf{F1} & \textbf{Rec} & \textbf{Prec} & \textbf{F1} & \textbf{Rec} & \textbf{Prec} & \textbf{F1} \\
\midrule
\multicolumn{14}{c}{\textbf{Direct inference}} \\
\midrule
\multicolumn{14}{l}{Proprietary} \\
Seed-2.1-Pro & \textbf{53.9} & \textbf{76.0} & \textbf{63.1} & 30.5 & \cellcolor{bpBlue2}\textbf{65.0} & \cellcolor{bpRed1}\textbf{70.8} & \cellcolor{bpBlue1}\textbf{67.8} & \cellcolor{bpRed2}\textbf{46.6} & \cellcolor{bpBlue2}\textbf{86.7} & \cellcolor{bpRed1}\textbf{60.6} & \textbf{96.8} & \textbf{99.4} & \textbf{98.1} \\
Gemini-3.8-Flash & 44.9 & 72.5 & 55.5 & 16.4 & \cellcolor{bpBlue3}\underline{64.3} & \cellcolor{bpRed1}\underline{70.2} & \cellcolor{bpBlue2}\underline{67.1} & \cellcolor{bpRed3}30.8 & \cellcolor{bpBlue2}83.4 & \cellcolor{bpRed2}44.9 & 94.0 & 98.8 & 96.3 \\
GPT-5.6 & 43.2 & 69.8 & 53.4 & 21.4 & \cellcolor{bpBlue2}56.0 & \cellcolor{bpRed1}65.9 & \cellcolor{bpBlue2}60.5 & \cellcolor{bpRed2}35.5 & \cellcolor{bpBlue3}84.0 & \cellcolor{bpRed1}50.0 & 92.4 & 99.2 & 95.7 \\
\multicolumn{14}{l}{Open-weight} \\
Kimi-K3 & \underline{47.5} & \underline{72.6} & \underline{57.4} & 26.8 & \cellcolor{bpBlue3}62.7 & \cellcolor{bpRed1}68.2 & \cellcolor{bpBlue2}65.3 & \cellcolor{bpRed2}\underline{36.2} & \cellcolor{bpBlue2}\underline{85.2} & \cellcolor{bpRed1}\underline{50.8} & \textbf{96.8} & \underline{99.3} & \underline{98.0} \\
Kimi-K2.6 & 37.6 & 62.8 & 47.0 & 25.5 & \cellcolor{bpBlue3}52.3 & \cellcolor{bpRed1}59.1 & \cellcolor{bpBlue2}55.5 & \cellcolor{bpRed2}27.1 & \cellcolor{bpBlue2}76.2 & \cellcolor{bpRed2}39.9 & 93.7 & 98.2 & 95.9 \\
MiniMax-M3 & 26.8 & 48.2 & 34.4 & 24.9 & \cellcolor{bpBlue2}38.1 & \cellcolor{bpRed1}44.9 & \cellcolor{bpBlue1}41.2 & \cellcolor{bpRed2}18.6 & \cellcolor{bpBlue3}62.7 & \cellcolor{bpRed1}28.6 & \underline{94.9} & 97.8 & 96.3 \\
Qwen3.5-122B-A10B & 20.0 & 44.4 & 27.5 & 21.4 & \cellcolor{bpBlue2}32.0 & \cellcolor{bpRed1}42.5 & \cellcolor{bpBlue2}36.5 & \cellcolor{bpRed2}10.5 & \cellcolor{bpBlue3}59.4 & \cellcolor{bpRed2}17.8 & 81.3 & 96.2 & 88.1 \\
Qwen3.6-27B & 19.9 & 40.1 & 26.6 & 21.2 & \cellcolor{bpBlue2}31.8 & \cellcolor{bpRed1}37.9 & \cellcolor{bpBlue2}34.6 & \cellcolor{bpRed2}11.0 & \cellcolor{bpBlue3}57.2 & \cellcolor{bpRed2}18.4 & 88.5 & 95.8 & 92.0 \\
Qwen3.5-27B & 19.3 & 39.5 & 25.9 & 18.6 & \cellcolor{bpBlue2}30.6 & \cellcolor{bpRed1}37.1 & \cellcolor{bpBlue2}33.6 & \cellcolor{bpRed2}10.6 & \cellcolor{bpBlue3}56.4 & \cellcolor{bpRed2}17.8 & 88.1 & 96.5 & 92.1 \\
GLM-5.3-Flash & 18.5 & 43.1 & 25.9 & 17.3 & \cellcolor{bpBlue2}29.9 & \cellcolor{bpRed1}41.0 & \cellcolor{bpBlue2}34.6 & \cellcolor{bpRed2}10.4 & \cellcolor{bpBlue3}62.9 & \cellcolor{bpRed2}17.9 & 84.7 & 96.6 & 90.2 \\
Qwen3.6-35B-A3B & 18.1 & 37.9 & 24.5 & 20.0 & \cellcolor{bpBlue2}29.6 & \cellcolor{bpRed1}36.7 & \cellcolor{bpBlue2}32.8 & \cellcolor{bpRed2}10.4 & \cellcolor{bpBlue3}56.3 & \cellcolor{bpRed1}17.6 & 86.8 & 95.8 & 91.1 \\
Qwen3-VL-235B-A22B-Thinking & 16.6 & 35.6 & 22.6 & 21.8 & \cellcolor{bpBlue2}27.0 & \cellcolor{bpRed1}34.0 & \cellcolor{bpBlue2}30.1 & \cellcolor{bpRed2}9.1 & \cellcolor{bpBlue3}50.8 & \cellcolor{bpRed2}15.4 & 91.0 & 96.0 & 93.4 \\
Qwen3-VL-235B-A22B-Instruct & 16.4 & 35.4 & 22.4 & 23.2 & \cellcolor{bpBlue2}26.9 & \cellcolor{bpRed1}34.1 & \cellcolor{bpBlue2}30.1 & \cellcolor{bpRed2}9.0 & \cellcolor{bpBlue3}51.2 & \cellcolor{bpRed2}15.3 & 88.3 & 95.8 & 91.9 \\
Qwen3.5-9B & 15.5 & 33.4 & 21.2 & 26.2 & \cellcolor{bpBlue2}24.4 & \cellcolor{bpRed1}30.9 & \cellcolor{bpBlue1}27.3 & \cellcolor{bpRed1}8.9 & \cellcolor{bpBlue3}51.9 & \cellcolor{bpRed1}15.2 & 86.8 & 95.2 & 90.8 \\
InternVL3.5-38B & 12.1 & 32.8 & 17.7 & 38.6 & \cellcolor{bpBlue1}18.6 & \cellcolor{bpRed1}29.3 & \cellcolor{bpBlue1}22.7 & \cellcolor{bpRed1}6.9 & \cellcolor{bpBlue3}50.0 & \cellcolor{bpRed1}12.2 & 66.6 & 93.7 & 77.8 \\
MiMo-VL-7B & 9.5 & 29.0 & 14.3 & 31.1 & \cellcolor{bpBlue2}17.0 & 28.2 & \cellcolor{bpBlue1}21.2 & \cellcolor{bpRed1}4.2 & \cellcolor{bpBlue3}43.6 & \cellcolor{bpRed1}7.6 & 31.5 & 95.7 & 47.3 \\
Keye-VL-1.5-8B & 8.5 & 24.0 & 12.5 & 22.6 & \cellcolor{bpBlue1}14.6 & \cellcolor{bpRed1}22.7 & \cellcolor{bpBlue1}17.8 & \cellcolor{bpRed1}3.6 & \cellcolor{bpBlue2}35.3 & \cellcolor{bpRed1}6.6 & 71.9 & 93.7 & 81.4 \\
InternVL3.5-8B & 7.9 & 22.2 & 11.6 & 40.3 & \cellcolor{bpBlue1}12.9 & \cellcolor{bpRed1}20.0 & \cellcolor{bpBlue1}15.6 & \cellcolor{bpRed1}4.3 & \cellcolor{bpBlue3}39.8 & \cellcolor{bpRed1}7.8 & 58.0 & 89.7 & 70.4 \\
\midrule
\multicolumn{14}{c}{\textbf{Agentic search}} \\
\midrule
\multicolumn{14}{l}{Proprietary} \\
Seed-2.1-Pro & \textbf{64.8} & \textbf{85.4} & \textbf{73.7} & 33.2 & \cellcolor{bpBlue2}\textbf{77.1} & \cellcolor{bpRed1}\textbf{82.2} & \cellcolor{bpBlue1}\textbf{79.6} & \cellcolor{bpRed2}\textbf{56.4} & \cellcolor{bpBlue1}\textbf{91.5} & \cellcolor{bpRed1}\textbf{69.8} & \underline{95.6} & \textbf{99.4} & \underline{97.4} \\
GPT-5.6 & \underline{61.7} & \underline{83.8} & \underline{71.1} & 29.4 & \cellcolor{bpBlue2}72.8 & \cellcolor{bpRed1}\underline{80.8} & \cellcolor{bpBlue1}\underline{76.6} & \cellcolor{bpRed2}\underline{54.6} & \cellcolor{bpBlue2}\underline{91.1} & \cellcolor{bpRed1}\underline{68.3} & 92.0 & \underline{99.3} & 95.5 \\
Gemini-3.8-Flash & 53.1 & 81.2 & 64.2 & 20.6 & \cellcolor{bpBlue3}\underline{73.3} & \cellcolor{bpRed1}79.8 & \cellcolor{bpBlue2}76.4 & \cellcolor{bpRed3}38.0 & \cellcolor{bpBlue2}88.6 & \cellcolor{bpRed2}53.2 & 93.2 & 98.8 & 95.9 \\
\multicolumn{14}{l}{Open-weight} \\
Kimi-K3 & 59.0 & 82.3 & 68.7 & 32.1 & \cellcolor{bpBlue2}71.6 & \cellcolor{bpRed1}79.3 & \cellcolor{bpBlue1}75.3 & \cellcolor{bpRed2}49.7 & \cellcolor{bpBlue2}90.4 & \cellcolor{bpRed1}64.2 & \textbf{96.7} & \underline{99.3} & \textbf{97.9} \\
Kimi-K2.6 & 44.1 & 69.3 & 53.9 & 27.5 & \cellcolor{bpBlue3}59.2 & \cellcolor{bpRed1}65.2 & \cellcolor{bpBlue2}62.0 & \cellcolor{bpRed2}32.9 & \cellcolor{bpBlue2}81.6 & \cellcolor{bpRed2}46.9 & 92.3 & 97.9 & 95.0 \\
GLM-5.3-Flash & 40.3 & 71.9 & 51.7 & 33.3 & \cellcolor{bpBlue2}53.7 & \cellcolor{bpRed1}67.0 & \cellcolor{bpBlue2}59.6 & \cellcolor{bpRed2}29.7 & \cellcolor{bpBlue2}85.2 & \cellcolor{bpRed2}44.0 & 87.7 & 96.7 & 92.0 \\
MiniMax-M3 & 38.9 & 70.1 & 50.0 & 39.0 & \cellcolor{bpBlue2}52.6 & \cellcolor{bpRed1}66.6 & \cellcolor{bpBlue2}58.8 & \cellcolor{bpRed2}28.1 & \cellcolor{bpBlue2}81.4 & \cellcolor{bpRed2}41.8 & 94.0 & 97.6 & 95.8 \\
Qwen3-VL-235B-A22B-Thinking & 27.3 & 51.0 & 35.6 & 34.8 & \cellcolor{bpBlue2}39.5 & \cellcolor{bpRed1}47.4 & \cellcolor{bpBlue2}43.1 & \cellcolor{bpRed2}18.2 & \cellcolor{bpBlue3}67.0 & \cellcolor{bpRed1}28.6 & 89.9 & 96.3 & 93.0 \\
Qwen3.5-122B-A10B & 25.3 & 49.4 & 33.5 & 26.8 & \cellcolor{bpBlue2}37.8 & \cellcolor{bpRed1}46.3 & \cellcolor{bpBlue2}41.6 & \cellcolor{bpRed2}16.3 & \cellcolor{bpBlue3}65.6 & \cellcolor{bpRed2}26.1 & 83.6 & 96.2 & 89.5 \\
Qwen3.6-27B & 24.2 & 46.7 & 31.9 & 27.2 & \cellcolor{bpBlue2}36.9 & \cellcolor{bpRed1}44.0 & \cellcolor{bpBlue2}40.2 & \cellcolor{bpRed2}15.2 & \cellcolor{bpBlue3}63.0 & \cellcolor{bpRed2}24.5 & 87.4 & 95.5 & 91.3 \\
Qwen3-VL-235B-A22B-Instruct & 24.5 & 47.9 & 32.4 & 24.1 & \cellcolor{bpBlue2}37.0 & \cellcolor{bpRed1}44.8 & \cellcolor{bpBlue2}40.5 & \cellcolor{bpRed2}15.3 & \cellcolor{bpBlue3}65.4 & \cellcolor{bpRed2}24.8 & 85.4 & 96.2 & 90.5 \\
Qwen3.6-35B-A3B & 22.3 & 44.6 & 29.8 & 24.3 & \cellcolor{bpBlue2}34.9 & \cellcolor{bpRed1}42.2 & \cellcolor{bpBlue2}38.2 & \cellcolor{bpRed2}12.5 & \cellcolor{bpBlue3}59.2 & \cellcolor{bpRed2}20.6 & 87.1 & 96.2 & 91.5 \\
Qwen3.5-27B & 22.1 & 44.3 & 29.5 & 27.4 & \cellcolor{bpBlue2}35.0 & \cellcolor{bpRed1}42.5 & \cellcolor{bpBlue2}38.4 & \cellcolor{bpRed2}12.8 & \cellcolor{bpBlue3}58.8 & \cellcolor{bpRed2}21.0 & 86.4 & 95.7 & 90.9 \\
Qwen3.5-9B & 16.0 & 33.5 & 21.6 & 27.9 & \cellcolor{bpBlue2}25.3 & \cellcolor{bpRed1}31.4 & \cellcolor{bpBlue1}28.0 & \cellcolor{bpRed2}9.0 & \cellcolor{bpBlue3}48.5 & \cellcolor{bpRed1}15.1 & 85.7 & 95.7 & 90.4 \\
\bottomrule
}
\sbox0{\setlength{\tabcolsep}{0pt}\begin{tabular}{l>{\columncolor{gray!10}}c>{\columncolor{gray!10}}c>{\columncolor{gray!10}}c c ccc ccc ccc}\sktablerows\end{tabular}}
\setlength{\tabcolsep}{\dimexpr(\linewidth-\wd0)/28\relax}
\begin{tabular}{l>{\columncolor{gray!10}}c>{\columncolor{gray!10}}c>{\columncolor{gray!10}}c c ccc ccc ccc}
\sktablerows
\end{tabular}
\end{table*}

\begin{figure*}[!t]
\centering
\includegraphics[width=\textwidth]{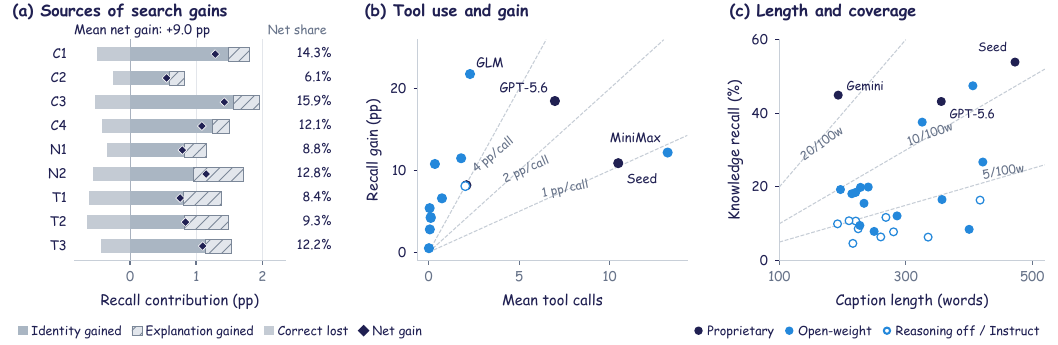}
\caption{\textbf{Search recovers knowledge; more calls or words need not yield more coverage.} \textbf{(a)} Mean recall gains across 14 paired configurations: identity (solid), explanation (hatched), lost correct hits (light gray), and net gains (diamonds). Percentages show domain shares of total net gain; domain codes follow Figure~\ref{fig:teaser}. \textbf{(b)} Mean tool calls per video versus recall gain. \textbf{(c)} Caption length versus knowledge recall. Panels (b) and (c) share a legend: navy/blue denotes proprietary/open-weight models; hollow markers denote reasoning-off/Instruct settings. Dashed lines indicate constant gain per call or recall per 100 words.}
\label{fig:diagnostic}
\end{figure*}

\subsection{Experimental Setup}
\label{sec:setup}
\paragraph{Models and evaluation protocol.}
Table~\ref{tab:main} compares proprietary and open-weight MLLMs under direct inference and agentic search. All models receive video frames without audio and the same instruction to describe visible content, state ``what things specifically are,'' and explain ``why things happen.'' They produce timestamped captions with spans they choose; titles and reference segments are withheld from all model inputs. Direct inference~\cite{geng2025webwatcher} uses parametric knowledge. Agentic search~\cite{liu2026videodr} permits web search and reverse-image search using video frames, capped at 50 tool calls or 20 minutes per video. Exact prompts and input settings appear in the supplement.

Agentic search measures end-to-end open-web retrieval and knowledge integration. Before returning results, tools filter URLs containing the ID of the source video and titles closely matching the original. These identifiers come from collection metadata and are not supplied in the prompt.

\subsection{Main Results}
\label{sec:main}\label{sec:analysis}
\paragraph{High coarse visual coverage coexists with limited knowledge expression.}
Table~\ref{tab:main} shows high coarse visual coverage by leading proprietary models (92.4--96.8\% recall), yet the strongest direct model recalls only 53.9\% of reference knowledge. All direct configurations cover Core knowledge better than Extra knowledge. Separating Identity and Explanation reveals distinct gaps: broad categories substitute for specific identities, while explanations are largely omitted. Search improves mean recall for both types, yet explanation coverage remains substantially lower.

\begin{table}[t]
\centering\scriptsize
\setlength{\tabcolsep}{2.4pt}
\renewcommand{\arraystretch}{1.02}
\caption{\textbf{Reasoning improves identity recall more than explanation recall.} Nine paired Off$\to$On switches under direct inference. $R_K$ is overall recall (\%); $\Delta$ columns give gains in overall, Identity, and Explanation recall (percentage points). All recalls use per-video normalization.}
\label{tab:reasoning_main}
\begin{tabular}{lrrrr}
\toprule
Model & $R_K$ & $\Delta R_K$ & $\Delta R_{\mathrm{Id}}$ & $\Delta R_{\mathrm{Exp}}$ \\
\midrule
Qwen3.5-122B & 10.7$\to$20.0 & +9.24 & +12.53 & +4.68 \\
Qwen3.5-27B & 10.0$\to$19.3 & +9.32 & +12.76 & +4.05 \\
Qwen3.5-9B & 8.6$\to$15.5 & +6.93 & +8.98 & +4.21 \\
Qwen3.6-35B-A3B & 11.7$\to$18.1 & +6.42 & +9.00 & +3.81 \\
Qwen3.6-27B & 10.8$\to$19.9 & +9.06 & +12.58 & +3.17 \\
InternVL3.5-38B & 7.8$\to$12.1 & +4.33 & +4.79 & +3.44 \\
InternVL3.5-8B & 4.6$\to$7.9 & +3.25 & +3.78 & +2.09 \\
Keye-VL-1.5-8B & 6.3$\to$8.5 & +2.11 & +2.64 & +0.69 \\
MiMo-VL-7B & 6.4$\to$9.5 & +3.13 & +4.12 & +1.26 \\
\bottomrule
\end{tabular}
\end{table}

\paragraph{Reasoning primarily improves specific identification.}
\label{sec:reasoning}\label{sec:errors}
Without external retrieval, reasoning improves knowledge recall and $F_1$ across all nine switches, as shown in Table~\ref{tab:reasoning_main}. Identity recall gains exceed explanation recall gains in every pair. In these nine open-weight configurations with reasoning enabled, explanation recall remains below 9\%, indicating that the improvements are concentrated in specific identification while explanatory coverage remains limited. The separate Qwen3-VL Instruct/Thinking checkpoint comparison yields little recall change. Complete paired results appear in the supplement.

\paragraph{Search expands coverage by resolving omissions and generic identities.}
\label{sec:agentic}
Search improves mean recall across all 14 pairs, as shown in Table~\ref{tab:main}. Gains extend to both identity and explanation recall in 13 configurations. Detailed label transitions show that most recovered coverage comes from filling omissions and replacing generic identities with specific ones; correcting previously wrong answers contributes less. Search captions also lose some previously correct content, so net gains reflect both newly covered knowledge and retained correct content. Figure~\ref{fig:diagnostic}(a) separates recovered identities, explanations, and lost correct content by domain, showing positive mean net gains across all nine domains. Paired bootstrap 95\% confidence intervals over videos exclude zero for 13 configurations; the smallest gain, for Qwen3.5-9B, has an interval spanning zero. Full subtype results, label transitions, and confidence intervals are provided in the supplement.

Tool use varies substantially: some configurations rarely search, while others search on nearly every video. The comparison across models in Figure~\ref{fig:diagnostic}(b) shows that call volume alone does not explain the variation in gains. MiniMax-M3 averages 13.2 calls per video, compared with 2.3 for GLM-5.3-Flash, yet achieves a smaller recall gain. A trajectory in the supplement illustrates one failure mode: retrieval centered on an incorrect candidate is followed by a mistaken identification in the final caption. Search also increases pooled UKR in all 14 pairs, showing that captions express more knowledge outside the reference scope; UKR measures this scope expansion rather than its factual quality.

\paragraph{Longer captions need not cover more knowledge.}
Figure~\ref{fig:diagnostic}(c) shows that longer captions do not consistently achieve greater knowledge recall across models. A controlled comparison applies the same 200-word cap to three models on the same 83 videos. GPT-5.6 and Gemini-3.8-Flash largely preserve recall, whereas Seed-2.1-Pro loses coverage. These results show that substantial knowledge coverage can be retained in shorter captions, while the effect of a shared length constraint varies across models. Full results appear in the supplement.

\paragraph{Explicit questioning elicits more knowledge.}
On 54 videos across nine domains, we compare captions for open-domain videos with answers to existing reference questions. Across five model configurations without search, targeted QA increases identity correctness by 18.4--24.6 percentage points and explanation correctness by 11.6--33.0 points on valid pairs for each model. Questions target a reference fact without stating its answer. They make the knowledge target explicit, whereas captioning requires models to select relevant facts from the depicted content. These consistent gains show that knowledge elicited by explicit questions is not necessarily expressed in the corresponding captions, distinguishing answering specified questions from selecting knowledge for captions. Full results and protocols appear in the supplement.

\subsection{Judge Reliability}
\label{sec:reliability}
We validate SENSE's LLM judges through blind human assessment. For forward keypoint scoring, DeepSeek achieves 94.52\% agreement across all verdict labels with human judgments on 730 caption--keypoint pairs (Cohen's $\kappa=0.8970$); agreement between human annotators is 97.67\% ($\kappa=0.9557$). For reverse scope assessment, DeepSeek achieves 89.47\% agreement ($\kappa=0.810$) across 50 reviewed videos. DeepSeek outperforms Qwen in human agreement in both directions and serves as our primary judge. The two judges also yield consistent knowledge $F_1$ rankings across all 41 configurations (Spearman's $\rho=0.998$, Kendall's $\tau_b=0.980$). Full results and protocols appear in the supplement.

\section{Conclusion}
\label{sec:conclusion}
A video caption should convey not only what is visible, but also what its subjects and events specifically are and what explains them. We introduced \ours\ to study this capability with knowledge references established through necessity screening, accuracy verification, and human review. SENSE evaluates knowledge expression, visual coverage, and knowledge beyond the references. Our evaluation reveals a persistent gap between describing visible content and expressing specific identities and explanations. Targeted questions elicit knowledge absent from captions, further distinguishing answering a specified question from selecting and expressing knowledge during caption generation. Reasoning and search help bridge the coverage gap, yet longer captions and more tool calls do not consistently yield greater knowledge coverage. Seen2Known provides a common basis for studying how models connect visual evidence with world knowledge and integrate both into captions that articulate what videos convey. Our evaluation focuses on knowledge grounded in visual content; assessing the factual accuracy of knowledge beyond the references remains an important direction for future evaluation.

\clearpage
\section*{LLM Usage Statement}
OpenAI Codex was used to assist with text refinement, manuscript feedback, code and LaTeX preparation, and figure creation. Model use for reference construction, caption generation, and evaluation is described in the paper and supplementary material. The authors reviewed the assisted outputs, verified the citations and claims, and take full responsibility for the submitted content.
{
\small
\bibliographystyle{ieeenat_fullname}
\bibliography{main}
}
\clearpage
\onecolumn
\raggedbottom
\setlength{\textfloatsep}{14pt plus 2pt minus 2pt}
\setlength{\floatsep}{12pt plus 2pt minus 2pt}
\setlength{\intextsep}{12pt plus 2pt minus 2pt}
\renewcommand{\topfraction}{0.95}
\renewcommand{\bottomfraction}{0.85}
\renewcommand{\textfraction}{0.05}
\renewcommand{\floatpagefraction}{0.75}
\setcounter{topnumber}{4}
\setcounter{bottomnumber}{4}
\setcounter{totalnumber}{6}
\captionsetup{font=small,skip=6pt,hypcap=false}
\makeatletter
\setlength{\@fptop}{0pt}
\setlength{\@fpsep}{14pt plus 2pt minus 2pt}
\setlength{\@fpbot}{0pt plus 1fil}
\makeatother
\tcbset{before skip=9pt,after skip=9pt}
\setcounter{table}{0}
\renewcommand{\thetable}{S\arabic{table}}
\renewcommand{\theHtable}{S\arabic{table}}
\setcounter{figure}{0}
\renewcommand{\thefigure}{S\arabic{figure}}
\renewcommand{\theHfigure}{S\arabic{figure}}
\maketitlesupplementary
\appendix
\newcommand{\vgood}[1]{\textcolor[HTML]{1A7F37}{\textbf{#1}}}
\newcommand{\vgen}[1]{\textcolor[HTML]{9A6700}{\textbf{#1}}}
\newcommand{\vbad}[1]{\textcolor[HTML]{CF222E}{\textbf{#1}}}
\newcommand{\kbadgeC}{\textcolor[HTML]{1A7F37}{\cmark}}
\newcommand{\kbadgeG}{\textcolor[HTML]{9A6700}{$\triangle$}}
\newcommand{\kbadgeI}{\textcolor[HTML]{CF222E}{\xmark}}
\newcommand{\kbadgeM}{\textcolor[HTML]{6E7781}{$\circ$}}

\section{Data Collection and Annotation}
\label{sec:supp_collection}
\subsection{Video Collection}
Candidate videos must have a minimum resolution of 720p; clips exhibiting severe compression artifacts, watermarks obscuring the primary subject, or multi-panel split screens are excluded. Talking-head lectures, vlogs, slideshows, fast montages, and subtitle-dominated commentary clips are removed. Audio tracks are stripped to prepare the visual-only model inputs. Each domain includes at most two clips per fine-grained topic, prioritizing clips with richer verified knowledge keypoints. A clip is excluded if its main subject is named only in uploader metadata and can be identified neither from visual features or on-screen signage nor through the top 8 Google Lens results on segment anchor frames.

Human review retains 671 of the 841 candidate clips; Table~\ref{tab:supp_taxonomy} gives their domain taxonomy and reference counts.
\begin{table}[H]
\centering\small
\setlength{\tabcolsep}{5.0pt}
\renewcommand{\arraystretch}{1.08}
\caption{\textbf{Collection taxonomy and final reference counts across nine domains.}}
\label{tab:supp_taxonomy}
\begin{adjustbox}{max width=\linewidth}
\begin{tabular}{l>{\raggedright\arraybackslash}p{3.9cm}p{7.0cm}rrrr}
\toprule
\textbf{Group} & \textbf{Domain} & \textbf{Subcategories} & \textbf{Videos} & \textbf{Core} & \textbf{Extra} & \textbf{Total $\mathcal{K}$} \\
\midrule
\multirow{2}{*}{Nature}
 & N1 Landforms, Geology \& Astronomy & Volcanic \& Lava Landforms; Glacial \& Periglacial; Karst \& Caves; Coastal \& Island; Desert \& Aeolian; Tectonic \& Canyons; Geysers \& Geothermal; Astronomical \& Atmospheric Optics & 52 & 137 & 199 & 336 \\
 & N2 Biology \& Ecology & Mammals; Birds; Reptiles \& Amphibians; Fish \& Marine Invertebrates; Insects \& Arachnids; Carnivorous \& Specialized Plants; Predation, Courtship, Metamorphosis \& Symbiosis & 86 & 241 & 342 & 583 \\
\midrule
\multirow{4}{*}{Culture}
 & C1 Architecture \& Places & Religious Architecture; Palaces \& Castles; Fortifications \& Walls; Vernacular Settlements; Civic, Industrial \& Bridges; Modern \& Contemporary Landmarks; Archaeological Sites & 85 & 231 & 365 & 596 \\
 & C2 Cultural Artifacts \& Art & Sculpture \& Reliefs; Paintings; Ceramics \& Porcelain; Metalwork \& Bronzes; Textiles \& Costumes; Manuscripts, Calligraphy \& Prints; Jade, Jewelry \& Conservation & 46 & 188 & 261 & 449 \\
 & C3 Folk Festivals \& Rituals & Religious Ceremonies; Seasonal \& Agricultural Festivals; Rites of Passage; Parades, Temple Fairs \& Carnivals; Ancestral \& Votive Rituals; Folk Competitive Customs & 91 & 320 & 325 & 645 \\
 & C4 Performance \& Competition & Traditional Sports; Niche Modern Sports; Martial Arts \& Combat; Traditional Instrumental Music; Folk \& Ritual Dance; Traditional Theater \& Opera & 83 & 239 & 207 & 446 \\
\midrule
\multirow{3}{*}{\shortstack[l]{Science \&\\Technology}}
 & T1 Crafts \& Production & Ceramics \& Cloisonn\'e; Weaving, Dyeing \& Embroidery; Metal Forging \& Casting; Woodwork \& Bamboo; Papermaking \& Printing; Glassblowing; Lacquerware; Industrial Lines & 81 & 269 & 306 & 575 \\
 & T2 Scientific Phenomena \& Experiments & Fluid Dynamics; Thermodynamics \& Phase Transitions; Optics; Electromagnetism \& Plasma; Chemical Reactions; Materials \& Mechanics; Micro-Biology; Acoustics \& Vibration & 76 & 230 & 319 & 549 \\
 & T3 Technology \& Engineering Systems & Aerospace \& Rockets; Robotics \& Autonomous Systems; Rail \& Specialized Vehicles; Aviation; Marine \& Offshore Engineering; Energy Facilities; Civil Infrastructure; Scientific Instruments & 71 & 210 & 265 & 475 \\
\midrule
\textbf{Total} & \textbf{9 Domains} & \textbf{Collection taxonomy} & \textbf{671} & \textbf{2,065} & \textbf{2,589} & \textbf{4,654} \\
\bottomrule
\end{tabular}
\end{adjustbox}
\end{table}

\paragraph{Data provenance, release, and ethics.}
Clips originate from publicly accessible online videos. We plan to release video identifiers, clip timestamps, verified references, supporting source URLs, and evaluation code for research use, rather than raw video files. Source attribution will be retained, and copyright and privacy concerns will be reviewed before release.

\subsection{Human Review}
\label{sec:supp_human}
\label{sec:supp_review_coverage}
\begin{figure}[H]
\centering
\includegraphics[width=0.88\linewidth,height=0.32\textheight,keepaspectratio]{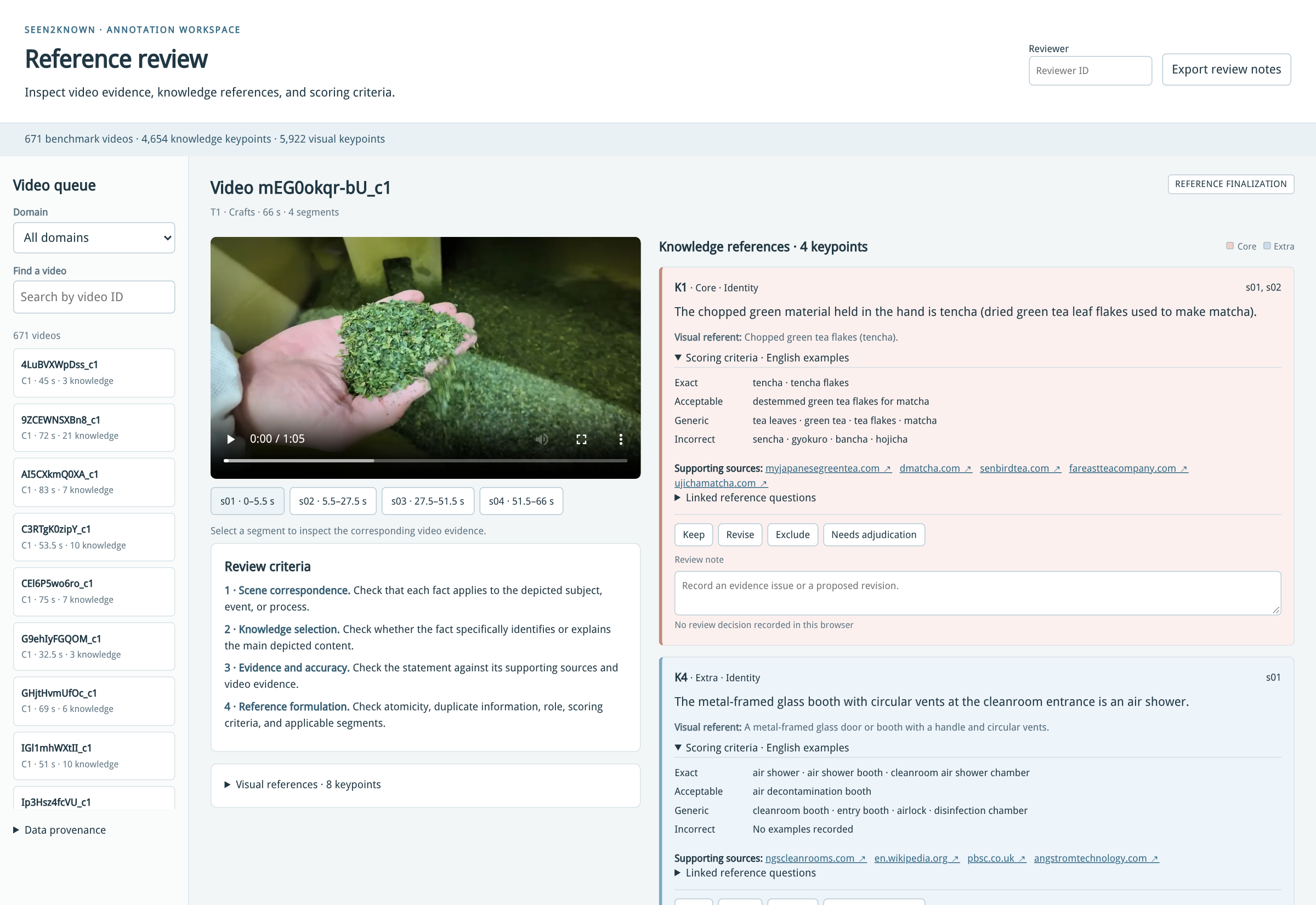}
\caption{\textbf{Reference-review interface.} Annotators inspect the video, supporting evidence, reference roles and types, and scoring criteria, and record revisions. The interface is shown in English.}
\label{fig:supp_review_interface}
\end{figure}

Six annotators, organized into two groups of three, are trained using a shared annotation manual (\cref{sec:supp_guidelines}). For knowledge selection and reference finalization, two annotators in each group independently review the assigned items, and the third adjudicates disagreements. Video selection and segmentation, and source and visual verification, each receive review by one annotator per item. Human review covers every item at each stage. Reviewers receive the machine outputs, supporting evidence, and flagged issues for each stage:
\begin{itemize}
\item \textbf{Stage 1 (Video collection and segmentation review):} Reviewers watch each candidate clip and its proposed event segments with flagged quality or identification issues and judge each clip as \emph{keep}, \emph{re-cut} (providing new timestamps), or \emph{drop} (recording a categorized reason).
\item \textbf{Stage 2 (Knowledge selection and question review):} Reviewers inspect segment keyframes, the merged scene graph, and candidate questions with counterfactual deletion rationales. They judge each question as \emph{keep}, \emph{rewrite} (clarifying the referent, narrowing to the filmed level, or adjusting Core/Extra assignment), \emph{merge}, or \emph{delete}, and add questions for missed core identities of featured subjects. Scene graphs and candidate questions are drafted using Gemini-3.8-Flash, Seed-2.1-Pro, and Kimi-K3. Candidates are pooled across these families and verified against external sources and frames in Stage~3.
\item \textbf{Stage 3 (Accuracy verification and manual search resolution):} Reviewers check every candidate answer against its supporting sources and corresponding video frames. For missing evidence, conflicting sources, or frame mismatches, they conduct additional searches and verify the evidence themselves, recording the sources that support the final decision.
\item \textbf{Stage 4 (Reference finalization):} Reviewers check the evidence, depicted referent, specificity, and valid segments of each knowledge and visual keypoint on the review platform (Figure~\ref{fig:supp_review_interface}). Applying \cref{sec:supp_guidelines}, they remove ineligible candidates, add omitted qualifying identities or explanations, resolve duplicate or compound propositions, and specify scoring boundaries. They also complete clip selection and topic deduplication.
\end{itemize}

\Needspace{11\baselineskip}
The review logs record the revisions below. All percentages use the 4,654 final knowledge keypoints as the denominator, counting each affected keypoint once per row. Additions may involve model-assisted drafting.

\begin{center}
\small
\begin{tabular}{@{}p{0.67\linewidth}rr@{}}
\toprule
Recorded revision & Keypoints & Share \\
\midrule
Any revision to the statement, role, scoring criteria, time span, or inclusion & $\geq$3,625 & 77.9\% \\
Statement rewrite & 456 & 9.8\% \\
Explicit addition & 244 & 5.2\% \\
Statement rewrite or explicit addition & 700 & 15.0\% \\
\bottomrule
\end{tabular}
\end{center}

\paragraph{Ranking sensitivity on added references.}
Using the main evaluation's existing judgments, we compare video-normalized knowledge-recall rankings on the 244 added keypoints with rankings on the complete reference for the same 169 videos. Spearman's $\rho$ is 0.971 across 27 Direct configurations and 0.996 across 14 Search configurations.

\subsection{Annotation Guidelines}
\label{sec:supp_guidelines}
\label{sec:supp_construction}
Specific identities and concrete explanations are candidates for admission. Whole--part relations locate components in context without automatically admitting facts about each component.

\begin{tcolorbox}[colback=violet!3!white, colframe=bpNavy, rounded corners, colbacktitle=bpBlue2, coltitle=bpNavy, fonttitle=\bfseries, title={Reference annotation principles}, fontupper=\small]
\textbf{1. Knowledge admission}

Each knowledge keypoint must meet four requirements:
\begin{itemize}
\item \textbf{Scene grounding.} The fact refers to a depicted subject, event, or process and applies within its annotated temporal scope. A name mentioned in a sign or caption does not by itself establish that the named object is depicted.
\item \textbf{Necessity beyond appearance.} The fact supplies a specific identity or explanation left unstated by a purely visual description. The deletion test identifies what would remain generically identified or unexplained if the fact were removed. Appearance, position, or motion alone does not qualify; descriptive wording may locate the referent without forming a separate knowledge keypoint. Unrelated background is excluded. Familiarity alone does not exclude a fact that explains the featured content.
\item \textbf{Evidence and visual correspondence.} Reliable sources support the fact, and the evidence concerns the same referent shown in the video. Identities must be supported by visual cues, on-screen text, or frame-based retrieval rather than uploader metadata alone.
\item \textbf{Appropriate granularity.} The knowledge matches the level of detail actually depicted. Reviewers narrow claims to the specificity supported by the evidence. Facts about unseen components, incidental details, and tangential history are excluded unless they resolve an identification or explanation gap for the featured content.
\end{itemize}

\textbf{2. Knowledge roles}

Core keypoints identify the main subjects and events. Extra keypoints supply supporting identities and explanations needed to understand those subjects and events, including mechanisms, purposes, and cultural meanings. Both categories follow the same admission criteria.

\medskip
\textbf{3. Reference specification}

Each retained fact is expressed as an atomic keypoint with supporting evidence, a depicted referent, and valid temporal intervals. Independently assessable identities and explanations are separated, while a single causal mechanism is kept intact. Aliases, translations, and repeated expressions of the same fact about the same referent are merged, combining their valid intervals. References about different referents or distinct facts remain separate. Identity references distinguish specific, acceptable, generic, and incorrect names. Explanation references specify the content required for a match and the boundaries separating a valid explanation from a vague or incorrect statement. Visual references describe observable subjects and actions without requiring their specific knowledge-based names.

\end{tcolorbox}

\begin{figure}[H]
\centering
\resizebox*{!}{0.34\textheight}{%
\begin{tabular}{@{}c@{}}
\includegraphics[width=0.85\linewidth,trim=0bp 439bp 0bp 48bp,clip]{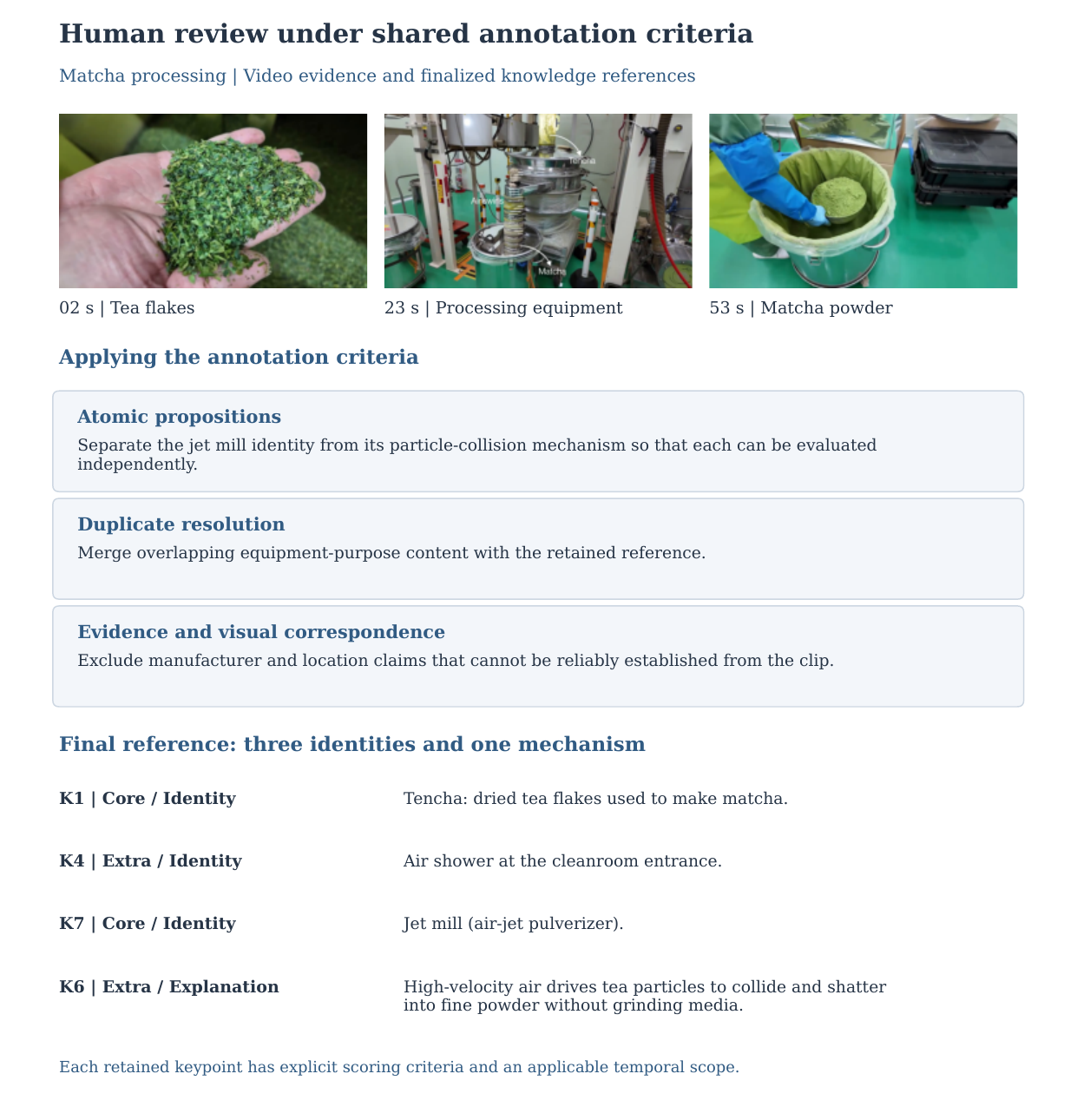}\\[-2pt]
\includegraphics[width=0.85\linewidth,trim=0bp 45bp 0bp 211bp,clip]{fig/reference_refinement_case.pdf}
\end{tabular}}
\caption{\textbf{Reference refinement for matcha processing.} Frame evidence, review decisions, and the resulting reference keypoints.}
\label{fig:reference_refinement_case}
\end{figure}

Visual drafts are generated from videos sampled at 2\,fps and frame-checked scene graphs, then checked against timestamped frames. Human reviewers verify their content and alignment to knowledge referents. The final reference contains 4,654 knowledge and 5,922 visual keypoints. Figure~\ref{fig:reference_refinement_case} illustrates the review on a matcha-processing clip.

\FloatBarrier

\section{Evaluation Settings}
\label{sec:supp_implementation}
All captioning inputs are silent and use the instructions in Section~\ref{sec:supp_prompts}. The evaluated models receive no video titles, reference segments, or reference keypoints. Table~\ref{tab:supp_model_configs} summarizes visual inputs and inference regimes. Reasoning outputs inside \texttt{<think>...</think>} are removed before scoring.

Search models can call \texttt{web\_search(query)} for up to ten Google titles, URLs, and snippets, or \texttt{image\_search(timestamp,bbox\_optional)} for up to ten Google Lens frame matches, both via Serper. Results matching the source video ID or its original title are filtered using collection metadata. The shared budget is 50 tool calls or 20 minutes per video.

SENSE evaluates all benchmark configurations using DeepSeek-V4-Pro-0813 (temperature 0, thinking disabled) as the primary text-only judge. For cross-judge reliability (Sec.~\ref{sec:supp_judge_reliability}) and caption length control (Table~\ref{tab:length_control}), we additionally use Qwen3.8-27B as a secondary text-only judge with the same decoding settings (temperature 0, thinking disabled). DeepSeek achieves higher human agreement in both forward keypoint scoring and reverse scope auditing (Table~\ref{tab:human_judge_agreement}), motivating its use as the primary judge.

\begin{description}
\item[Knowledge (Pass 1).] The judge checks the referent and identity specificity or explanation content. Prompt labels \texttt{too\_general} and \texttt{wrong} map to \texttt{generic} and \texttt{incorrect} in the main text. A normalized supporting quotation must reach 80\% character-span coverage, and at least half of the supporting caption line must fall within the reference intervals expanded by 1\,s.
\item[Visual (Pass 2).] The judge checks coverage of visible subjects and actions. Specific names and incidental appearance details are optional. Verification checks the normalized quotation in the cited line and segment overlap with a 2\,s tolerance. Failed quotation or time checks in Passes 1 and 2 yield Missing.
\item[Scope (Pass 3).] The judge matches eligible knowledge to reference questions and deduplicates repeated information. Table~\ref{tab:ukr_aggregation} reports macro UKR and eligible-output coverage; \cref{sec:full_scope_prompt} specifies how unresolved items are handled.
\end{description}
\begin{table}[H]
\centering\small
\setlength{\tabcolsep}{3.2pt}
\renewcommand{\arraystretch}{1.08}
\caption{\textbf{Visual inputs and inference settings.} We use each model's supported visual input protocol. Native video interfaces receive full clips and handle frame sampling. GPT-5.6 receives 50 uniformly sampled frames spanning the full clip through its multi-image API, following the \href{https://capability-bench.github.io/}{CAPability} setup and fitting the image budget of the endpoint used. Off/On denotes the reasoning switch, and Instruct/Thinking denotes separate Qwen3-VL checkpoints.}
\label{tab:supp_model_configs}
\begin{adjustbox}{max width=\linewidth}
\begin{tabular}{lcccc}
\toprule
\textbf{Model Family} & \textbf{Spatial Budget} & \textbf{Frame rate (fps)} & \textbf{Frame / Video Budget} & \textbf{Regimes} \\
\midrule
\multicolumn{5}{l}{\textit{Proprietary Models}} \\
Seed-2.1-Pro & 720p native video & Native & Full clip & Direct, Search \\
Gemini-3.8-Flash & 720p native video & Native & Full clip & Direct, Search \\
GPT-5.6 & Original frame size & Uniform & 50 frames & Direct, Search \\
\midrule
\multicolumn{5}{l}{\textit{Open-Weight Models}} \\
GLM-5.3-Flash & 720p native video & Native & Full clip & Direct, Search \\
MiniMax-M3 & 720p native video & Native & Full clip & Direct, Search \\
Kimi-K3 & Adaptive patch budget & 2 / Native & Full clip & Direct, Search \\
Kimi-K2.6 & Up to 4,096 patches/frame & 2 & Context-adaptive & Direct, Search \\
Qwen3-VL-235B-A22B & 262,144 ($512\times 512$) & 2 & 768 frames & Instruct, Thinking, Search \\
Qwen3.5 (9B / 27B / 122B) & 262,144 ($512\times 512$) & 2 & 768 frames & Off, On, Search \\
Qwen3.6 (27B / 35B-A3B) & 262,144 ($512\times 512$) & 2 & 768 frames & Off, On, Search \\
InternVL3.5 (8B / 38B) & 200,704 ($448\times 448$) & 2 & 100 frames & Off, On \\
Keye-VL-1.5-8B & Up to 768 tokens/frame & 2 & 65,536 tokens/clip & Off, On \\
MiMo-VL-7B & 100,352 pixels & 2 & 200 frames & Off, On \\
\bottomrule
\end{tabular}
\end{adjustbox}

\end{table}
\FloatBarrier

\section{Additional Results}
\label{sec:supp_analysis}
\label{sec:supp_results}

We recompute recall from saved Pass~1 judgments, restoring only semantically correct keypoints whose supporting quotation was located but whose temporal overlap was insufficient. Across the 41 benchmark configurations, mean knowledge recall rises from 25.3\% to 25.9\%, narrowing its gap with the original visual recall from 56.1 to 55.5 percentage points.

\subsection{Reasoning and Search}
\label{sec:supp_reasoning}
Table~\ref{tab:agentic} completes the reasoning comparisons in the main paper. Table~\ref{tab:search_transitions_main} gives gains by knowledge type for all 14 direct/search pairs. Overall-gain intervals use 2,000 paired bootstrap resamples of the 671 videos.
\begin{table}[H]
\centering\small
\setlength{\tabcolsep}{2.4pt}
\renewcommand{\arraystretch}{1.08}
\caption{\textbf{Complete paired reasoning results (\%).} Off$\to$On for nine switches; Instruct$\to$Thinking for the separate Qwen3-VL checkpoints ($\ddagger$). The final two columns give absolute identity and explanation recall with reasoning On (Thinking for Qwen3-VL).}
\label{tab:agentic}
\begin{adjustbox}{max width=\linewidth}
\begin{tabular}{lccccrr}
\toprule
Model & $\RK$ & $\Delta \RK$ & F1 & $\RV$ & $R_{\mathrm{Id}}^{\mathrm{On}}$ & $R_{\mathrm{Exp}}^{\mathrm{On}}$ \\
\midrule
Qwen3-VL-235B$^\ddagger$ & 16.4$\to$16.6 & \cellcolor{bpGrey}+0.16 & 22.4$\to$22.6 & 88.3$\to$91.0 & 23.9 & 6.1 \\
Qwen3.5-122B & 10.7$\to$20.0 & \cellcolor{bpBlue3}+9.24 & 16.2$\to$27.5 & 63.7$\to$81.3 & 28.2 & 7.4 \\
Qwen3.5-27B & 10.0$\to$19.3 & \cellcolor{bpBlue3}+9.32 & 14.3$\to$25.9 & 77.6$\to$88.1 & 26.8 & 8.6 \\
Qwen3.5-9B & 8.6$\to$15.5 & \cellcolor{bpBlue2}+6.93 & 12.6$\to$21.2 & 73.2$\to$86.8 & 21.5 & 7.1 \\
Qwen3.6-35B-A3B & 11.7$\to$18.1 & \cellcolor{bpBlue2}+6.42 & 16.7$\to$24.5 & 76.9$\to$86.8 & 25.6 & 7.4 \\
Qwen3.6-27B & 10.8$\to$19.9 & \cellcolor{bpBlue3}+9.06 & 15.5$\to$26.6 & 77.8$\to$88.5 & 28.0 & 7.6 \\
InternVL3.5-38B & 7.8$\to$12.1 & \cellcolor{bpBlue2}+4.33 & 11.6$\to$17.7 & 65.4$\to$66.6 & 16.8 & 4.8 \\
InternVL3.5-8B & 4.6$\to$7.9 & \cellcolor{bpBlue1}+3.25 & 7.3$\to$11.6 & 49.6$\to$58.0 & 10.7 & 3.1 \\
Keye-VL-1.5-8B & 6.3$\to$8.5 & \cellcolor{bpBlue1}+2.11 & 9.4$\to$12.5 & 74.4$\to$71.9 & 12.6 & 1.6 \\
MiMo-VL-7B & 6.4$\to$9.5 & \cellcolor{bpBlue1}+3.13 & 10.1$\to$14.3 & 27.7$\to$31.5 & 14.2 & 2.0 \\
\bottomrule
\end{tabular}
\end{adjustbox}
\end{table}
\begin{table}[H]
\centering\small
\setlength{\tabcolsep}{5pt}
\caption{\textbf{Paired search gains by knowledge type (percentage points).} The interval is for overall recall gain. Reasoning settings are fixed within each pair; Qwen3.5/3.6 use reasoning.}
\label{tab:search_transitions_main}
\begin{tabular}{lrrrr}
\toprule
Model & $\Delta R_K$ & $\Delta R_{\mathrm{Id}}$ & $\Delta R_{\mathrm{Exp}}$ & 95\% interval \\
\midrule
GLM-5.3-Flash & +21.82 & +24.13 & +16.60 & [19.53, 24.02] \\
GPT-5.6 & +18.48 & +17.43 & +19.92 & [16.50, 20.52] \\
MiniMax-M3 & +12.15 & +13.99 & +8.89 & [10.20, 14.13] \\
Kimi-K3 & +11.52 & +9.49 & +15.25 & [9.51, 13.63] \\
Seed-2.1-Pro & +10.89 & +11.02 & +10.46 & [8.79, 12.99] \\
Qwen3-VL Thinking & +10.76 & +11.96 & +7.09 & [9.08, 12.47] \\
Gemini-3.8-Flash & +8.19 & +9.30 & +5.77 & [6.41, 9.86] \\
Qwen3-VL Instruct & +8.06 & +9.70 & +4.47 & [6.33, 9.61] \\
Kimi-K2.6 & +6.55 & +7.09 & +3.66 & [4.75, 8.47] \\
Qwen3.5-122B & +5.36 & +5.99 & +4.63 & [3.61, 6.92] \\
Qwen3.6-27B & +4.32 & +5.80 & +2.56 & [2.89, 5.76] \\
Qwen3.6-35B-A3B & +4.18 & +5.34 & +0.95 & [2.80, 5.70] \\
Qwen3.5-27B & +2.84 & +3.42 & +1.40 & [1.35, 4.34] \\
Qwen3.5-9B & +0.45 & +0.34 & -0.29 & [-0.88, 1.72] \\
\bottomrule
\end{tabular}
\end{table}

\paragraph{Label transitions.}
Table~\ref{tab:search_transitions_detail} separates knowledge recovered through greater specificity, filled omissions, and corrected errors from previously correct knowledge lost after search. Each transition contributes its video's inverse reference count to recall, averaged over the 671 videos.
\begin{table}[H]
\centering\small
\setlength{\tabcolsep}{2.4pt}
\renewcommand{\arraystretch}{1.08}
\caption{\textbf{Paired label transitions under search (percentage points).} Specificity: Generic$\to$Correct; Omission: Missing$\to$Correct; Error: Incorrect$\to$Correct; Lost: Correct$\to$non-Correct. Contributions use the video normalization of overall recall. Qwen3.5/3.6 use reasoning.}
\label{tab:search_transitions_detail}
\begin{adjustbox}{max width=\linewidth}
\begin{tabular}{lrrrrr}
\toprule
\multirow{2}{*}{Model} & \multicolumn{3}{c}{Gained coverage (+)} & Lost ($-$) & \multirow{2}{*}{Net $\Delta R_K$} \\
\cmidrule(lr){2-4}
 & Specificity & Omission & Error & & \\
\midrule
GLM-5.3-Flash & +9.71 & +14.92 & +0.30 & $-$3.12 & \textbf{+21.82} \\
GPT-5.6 & +7.86 & +12.52 & +0.81 & $-$2.72 & \textbf{+18.48} \\
MiniMax-M3 & +7.36 & +7.71 & +2.46 & $-$5.37 & \textbf{+12.15} \\
Kimi-K3 & +6.67 & +10.23 & +0.28 & $-$5.66 & \textbf{+11.52} \\
Seed-2.1-Pro & +6.38 & +9.30 & +1.17 & $-$5.96 & \textbf{+10.89} \\
Qwen3-VL Thinking & +5.95 & +6.81 & +0.30 & $-$2.29 & \textbf{+10.76} \\
Gemini-3.8-Flash & +6.14 & +7.19 & +0.30 & $-$5.45 & \textbf{+8.19} \\
Qwen3-VL Instruct & +5.15 & +5.39 & +0.50 & $-$2.99 & \textbf{+8.06} \\
Kimi-K2.6 & +5.33 & +6.59 & +0.44 & $-$5.81 & \textbf{+6.55} \\
Qwen3.5-122B & +3.71 & +6.07 & +0.18 & $-$4.61 & \textbf{+5.36} \\
Qwen3.6-27B & +3.87 & +4.16 & +0.42 & $-$4.13 & \textbf{+4.32} \\
Qwen3.6-35B-A3B & +4.01 & +3.51 & +0.40 & $-$3.74 & \textbf{+4.18} \\
Qwen3.5-27B & +3.50 & +3.14 & +0.65 & $-$4.44 & \textbf{+2.84} \\
Qwen3.5-9B & +2.41 & +2.35 & +0.28 & $-$4.59 & \textbf{+0.45} \\
\bottomrule
\end{tabular}
\end{adjustbox}
\end{table}

\paragraph{Search trajectory.}
\label{sec:trajectory_examples}
A Gemini-3.8-Flash trajectory in an electro-optic experiment illustrates candidate-centered retrieval errors. The model searches a frame at 19\,s, queries ``kerr cell,'' narrows the search to YouTube, and searches the title of a returned demonstration. Its final caption identifies a Kerr cell, while the reference identifies a Pockels cell with a potassium dihydrogen phosphate crystal.

\subsection{Knowledge Types and Domains}
\label{sec:supp_fine_grained}
Table~\ref{tab:type_labels} summarizes final knowledge verdicts by type. Table~\ref{tab:domain_diagnostic} reports domain recalls averaged over the same 14 paired configurations. Domain intervals use 5,000 paired resamples of videos within each domain.
\begin{table}[H]
\centering\small
\setlength{\tabcolsep}{3.0pt}
\caption{\textbf{Knowledge verdicts averaged over the 14 paired configurations (\%).} Proportions are normalized per video within each type. Generic does not apply to explanations.}
\label{tab:type_labels}
\begin{adjustbox}{max width=\linewidth}
\begin{tabular}{llrrrr}
\toprule
Type & Setting & Correct ($R$) & Generic & Incorrect & Missing \\
\midrule
Identity & Direct & 37.1 & 35.6 & 2.9 & 24.4 \\
Explanation & Direct & 15.2 & -- & 0.7 & 84.2 \\
Identity & Search & 46.8 & 28.4 & 3.8 & 21.0 \\
Explanation & Search & 22.4 & -- & 0.8 & 76.8 \\
\bottomrule
\end{tabular}
\end{adjustbox}
\end{table}
\begin{table}[H]
\centering\small
\setlength{\tabcolsep}{3.3pt}
\caption{\textbf{Domain recall averaged over the 14 paired configurations.} Scores are percentages; gains and paired bootstrap intervals are percentage points.}
\label{tab:domain_diagnostic}
\begin{adjustbox}{max width=\linewidth}
\begin{tabular}{lrrrl}
\toprule
Domain & Direct & Search & Gain & 95\% interval \\
\midrule
C1 & 32.0 & 42.2 & +10.2 & [8.4, 12.0] \\
C2 & 27.4 & 35.4 & +8.0 & [6.0, 10.2] \\
C3 & 21.3 & 31.8 & +10.5 & [9.0, 12.2] \\
C4 & 22.3 & 31.1 & +8.8 & [7.4, 10.1] \\
N1 & 32.7 & 42.9 & +10.2 & [7.9, 12.6] \\
N2 & 34.3 & 43.2 & +9.0 & [7.5, 10.6] \\
T1 & 27.5 & 33.8 & +6.3 & [4.9, 7.6] \\
T2 & 31.4 & 38.8 & +7.4 & [5.7, 9.1] \\
T3 & 28.8 & 39.1 & +10.4 & [8.5, 12.3] \\
\bottomrule
\end{tabular}
\end{adjustbox}
\end{table}

\subsection{Caption Length Control}
We use the 83 videos from the original length-control experiment that are in the final benchmark. Free-form and 200-word captions are scored against the same references.
\begin{table}[H]
\centering\footnotesize
\setlength{\tabcolsep}{7.5pt}
\renewcommand{\arraystretch}{1.04}
\caption{\textbf{Caption length control on the same 83 videos.} Free-form$\to$200-word-cap results. Overall recall ($R_K$) is reported under both the primary judge (DeepSeek-V4-Pro) and the secondary judge (Qwen3.8-27B) using video-normalized aggregation; class recall is the fraction of correct references within each class under the primary judge.}
\label{tab:length_control}
\begin{tabular}{lcccccc}
\toprule
 & & \multicolumn{2}{c}{$\RK$ (Overall, \%)} & \multicolumn{3}{c}{Content Recall by Keypoint Class (\%)} \\
\cmidrule(lr){3-4}\cmidrule(lr){5-7}
\textbf{Model} & \textbf{Words} & \textbf{DeepSeek-V4-Pro} & \textbf{Qwen3.8-27B} & \textbf{Core} & \textbf{Extra Identity} & \textbf{Explanation} \\
\midrule
Seed-2.1-Pro & 462$\to$134 & 54.3$\to$36.1 & 50.8$\to$37.6 & 61.5$\to$43.0 & 58.4$\to$46.8 & 38.5$\to$12.1 \\
GPT-5.6 & 368$\to$192 & 47.8$\to$48.8 & 46.2$\to$47.8 & 62.3$\to$57.0 & 49.4$\to$51.9 & 28.0$\to$28.5 \\
Gemini-3.8-Flash & 194$\to$124 & 43.7$\to$48.6 & 43.9$\to$47.6 & 65.7$\to$68.3 & 37.7$\to$41.6 & 15.9$\to$18.8 \\
\bottomrule
\end{tabular}
\end{table}

\subsection{Captioning and Targeted Questioning}
\label{sec:supp_qa_probing}
We select six videos per domain by a fixed hash ordering, yielding 54 videos. Existing questions are screened before reading model answers to retain those asking for the linked knowledge without stating its answer. Each question is answered independently with the video and without search, dialogue, reference answers, or captions.

For Qwen3.5-9B/27B/122B-A10B, fresh captions and QA answers use identical video inputs (8\,fps, at most 128 frames) and decoding settings: reasoning off, temperature 0.7, top-$p$ 0.8, and 8,192 output tokens. Gemini and Seed use their published direct captions and new QA answers. Question-eligibility screening is model-assisted. Valid-pair counts vary by model: request failures, unavailable judgments, and unresolved eligibility are excluded rather than labeled Missing. DeepSeek applies the Pass~1 specificity and explanation criteria to valid within-model pairs. Both Qwen arms use semantic scoring with supporting-quotation checks and no temporal-overlap check. For Gemini and Seed, Table~\ref{tab:qa_probing} uses the published caption scores, which include quotation and temporal-overlap checks. Their standalone QA answers are scored for content with supporting quotations verified against the answer, without a temporal-overlap check. On the same pairs, waiving caption temporal overlap while retaining quotation verification yields identity and explanation gains of +24.6/+32.3~pp for Gemini and +20.7/+32.0~pp for Seed. Table~\ref{tab:qa_probing} reports correctness over paired keypoints, with 10,000 bootstrap resamples clustered by video and stratified by domain.
\begin{center}
\begin{minipage}{\linewidth}
\centering\footnotesize
\setlength{\tabcolsep}{4pt}
\captionof{table}{\textbf{Explicit questions elicit more correct reference knowledge than open captions.} Eligible pairs scored for each model; correctness is a keypoint proportion, not the recall on the full benchmark using video normalization. Gap intervals use paired bootstrap clustered by video.}
\label{tab:qa_probing}
\begin{tabular}{llrrrr}
\toprule
Model & Type & Pairs & Caption (\%) & QA (\%) & Gap in pp [95\% interval] \\
\midrule
Gemini-3.8-Flash & Identity & 134 & 56.7 & 81.3 & +24.6 [17.1, 32.8] \\
Gemini-3.8-Flash & Explanation & 93 & 21.5 & 53.8 & +32.3 [24.4, 39.8] \\
Seed-2.1-Pro & Identity & 164 & 56.1 & 78.0 & +22.0 [14.2, 29.8] \\
Seed-2.1-Pro & Explanation & 97 & 41.2 & 74.2 & +33.0 [22.2, 43.3] \\
Qwen3.5-9B & Identity & 135 & 12.6 & 34.1 & +21.5 [12.5, 30.5] \\
Qwen3.5-9B & Explanation & 86 & 4.7 & 16.3 & +11.6 [3.7, 19.5] \\
Qwen3.5-27B & Identity & 141 & 14.2 & 32.6 & +18.4 [7.7, 28.9] \\
Qwen3.5-27B & Explanation & 89 & 6.7 & 28.1 & +21.3 [13.0, 31.2] \\
Qwen3.5-122B-A10B & Identity & 156 & 17.9 & 37.2 & +19.2 [9.8, 28.4] \\
Qwen3.5-122B-A10B & Explanation & 93 & 6.5 & 18.3 & +11.8 [5.8, 17.6] \\
\bottomrule
\end{tabular}
\end{minipage}
\end{center}

\begin{table}[H]
\centering\small
\setlength{\tabcolsep}{5pt}
\renewcommand{\arraystretch}{1.04}
\caption{\textbf{Macro UKR and eligible-output coverage (\%).} Cov. is the percentage of the 671 videos with a successful judgment and eligible knowledge. On/Off are reasoning settings; Instruct/Thinking are separate checkpoints. A dash denotes an unevaluated search configuration.}
\label{tab:ukr_aggregation}
\begin{adjustbox}{max width=\linewidth}
\begin{tabular}{lrrrr}
\toprule
 & \multicolumn{2}{c}{Direct} & \multicolumn{2}{c}{Search} \\
\cmidrule(lr){2-3}\cmidrule(lr){4-5}
Model / mode & Macro & Cov. & Macro & Cov. \\
\midrule
Gemini-3.8-Flash & 14.68 & 97.2 & 19.14 & 99.0 \\
GLM-5.3-Flash & 14.08 & 69.3 & 30.43 & 94.9 \\
GPT-5.6 & 20.46 & 92.4 & 29.26 & 94.8 \\
InternVL3.5-38B, Off & 15.35 & 52.5 & -- & -- \\
InternVL3.5-38B, On & 34.87 & 80.5 & -- & -- \\
InternVL3.5-8B, Off & 15.21 & 39.3 & -- & -- \\
InternVL3.5-8B, On & 32.75 & 63.9 & -- & -- \\
Keye-VL-1.5-8B, Off & 17.53 & 36.4 & -- & -- \\
Keye-VL-1.5-8B, On & 21.55 & 52.8 & -- & -- \\
Kimi-K2.6 & 23.96 & 93.4 & 26.01 & 97.2 \\
Kimi-K3 & 24.96 & 96.7 & 30.11 & 99.7 \\
MiMo-VL-7B, Off & 20.91 & 43.5 & -- & -- \\
MiMo-VL-7B, On & 23.56 & 63.8 & -- & -- \\
MiniMax-M3 & 23.25 & 89.9 & 37.45 & 97.0 \\
Qwen3-VL-235B Instruct & 20.53 & 74.4 & 23.35 & 84.8 \\
Qwen3-VL-235B Thinking & 20.27 & 68.3 & 30.52 & 86.7 \\
Qwen3.5-122B, Off & 17.47 & 55.1 & -- & -- \\
Qwen3.5-122B, On & 20.94 & 81.8 & 26.04 & 91.4 \\
Qwen3.5-27B, Off & 17.27 & 50.5 & -- & -- \\
Qwen3.5-27B, On & 17.62 & 78.5 & 26.76 & 86.6 \\
Qwen3.5-9B, Off & 23.69 & 57.1 & -- & -- \\
Qwen3.5-9B, On & 27.50 & 73.6 & 26.43 & 76.3 \\
Qwen3.6-27B, Off & 18.59 & 59.8 & -- & -- \\
Qwen3.6-27B, On & 20.32 & 80.6 & 25.73 & 87.6 \\
Qwen3.6-35B-A3B, Off & 17.57 & 61.8 & -- & -- \\
Qwen3.6-35B-A3B, On & 19.73 & 75.9 & 24.14 & 82.4 \\
Seed-2.1-Pro & 30.66 & 97.8 & 33.09 & 99.6 \\
\bottomrule
\end{tabular}
\end{adjustbox}
\end{table}

\FloatBarrier

\section{Judge Reliability}
\label{sec:supp_judge_reliability}
\label{sec:supp_scope}
Forward evaluation uses 730 caption--keypoint judgments (304 knowledge and 426 visual) labeled independently by two blind human annotators. Scope evaluation uses blind category assignments on 50 videos. Reviewers assign category labels without viewing either judge's output; scope agreement is computed over category assignments, rather than video-level outcomes. Table~\ref{tab:human_judge_agreement} reports human agreement for DeepSeek-V4-Pro-0813 (primary) and Qwen3.8-27B (secondary), alongside inter-annotator agreement.

\begin{table}[H]
\centering\small
\setlength{\tabcolsep}{7pt}
\caption{\textbf{Human agreement in forward scoring and scope evaluation.} Forward scoring uses all applicable verdict labels; scope evaluation uses category labels.}
\label{tab:human_judge_agreement}
\begin{tabular}{llrr}
\toprule
Evaluation & Comparison & Agreement (\%) & Cohen's $\kappa$ \\
\midrule
Forward & Human--DeepSeek & 94.52 & 0.8970 \\
Forward & Human--Qwen & 92.88 & 0.8641 \\
Forward & Human--Human & 97.67 & 0.9557 \\
Scope & Human--DeepSeek & 89.47 & 0.810 \\
Scope & Human--Qwen & 78.95 & 0.568 \\
Scope & Human--Human & 92.11 & 0.846 \\
\bottomrule
\end{tabular}
\end{table}

Across all 671 videos and 41 model configurations, DeepSeek and Qwen3.8-27B yield knowledge $F_1$ rank correlations of Spearman's $\rho=0.998$ and Kendall's $\tau_b=0.980$. Agreement over 190,304 jointly scored knowledge verdicts (excluding automatically assigned decisions for empty captions) is 85.67\% ($\kappa=0.759$) after quotation and temporal verification. These comparisons use identical captions, references, and aggregation rules.
\FloatBarrier

\Needspace{0.55\textheight}
\section{Qualitative Example}
\label{sec:supp_examples}
\begin{figure}[H]
\centering
\begin{tcolorbox}[colback=bpGrey, colframe=bpNavy!35, rounded corners, colbacktitle=bpBlue1, coltitle=bpNavy, boxrule=0.6pt, left=5pt, right=5pt, top=5pt, bottom=5pt, fontupper=\scriptsize]
  \begin{minipage}{\linewidth}
    \centering
    \setlength{\tabcolsep}{2pt}
    \begin{tabular}{ccccc}
      \includegraphics[width=0.16\linewidth]{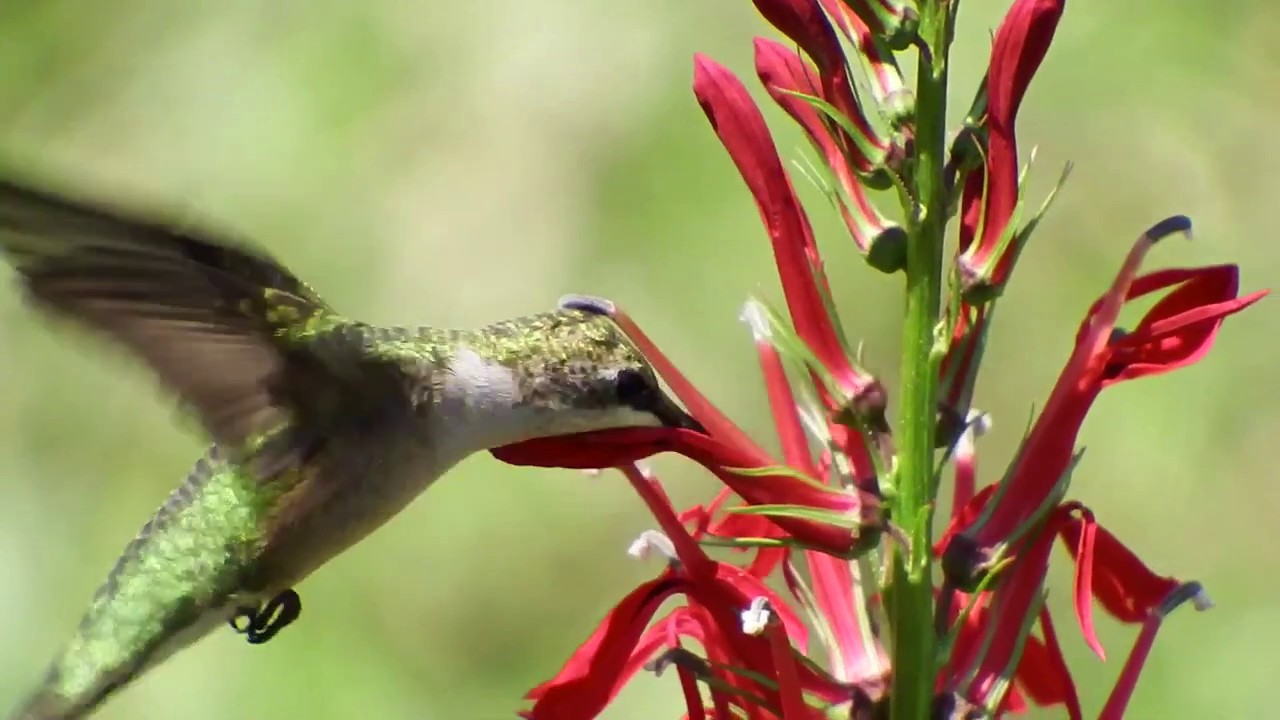} &
      \includegraphics[width=0.16\linewidth]{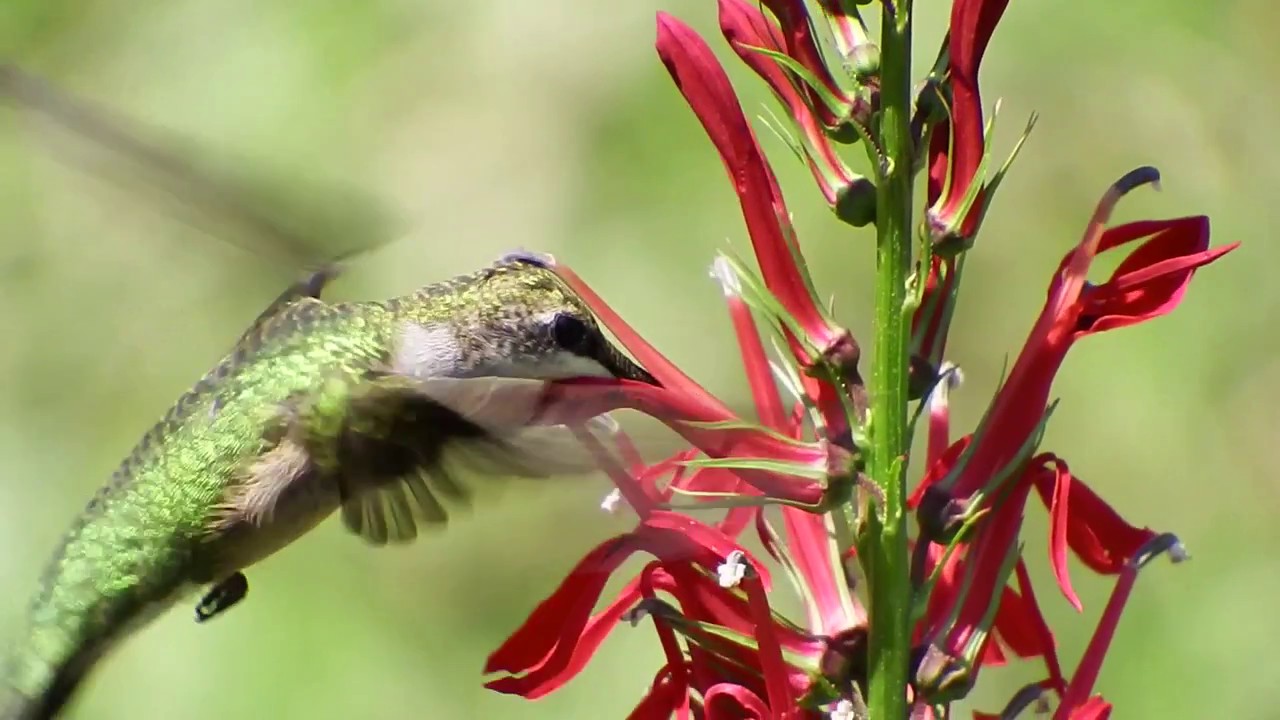} &
      \includegraphics[width=0.16\linewidth]{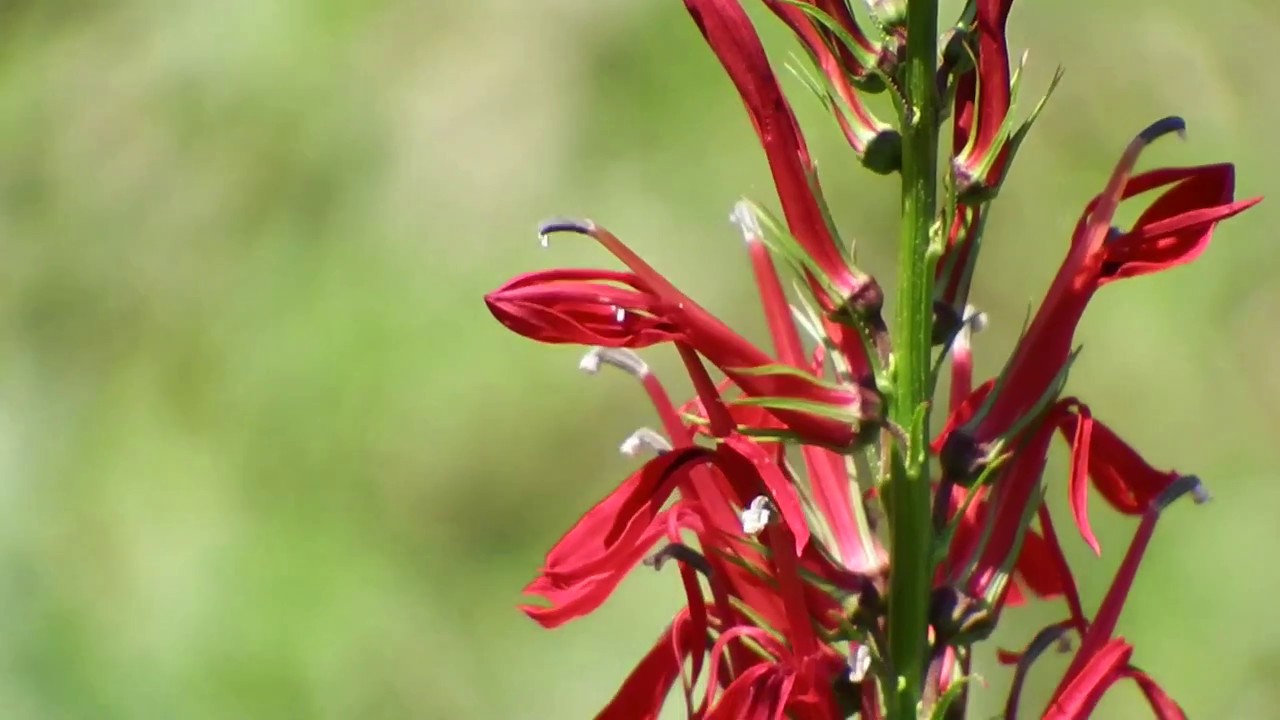} &
      \includegraphics[width=0.16\linewidth]{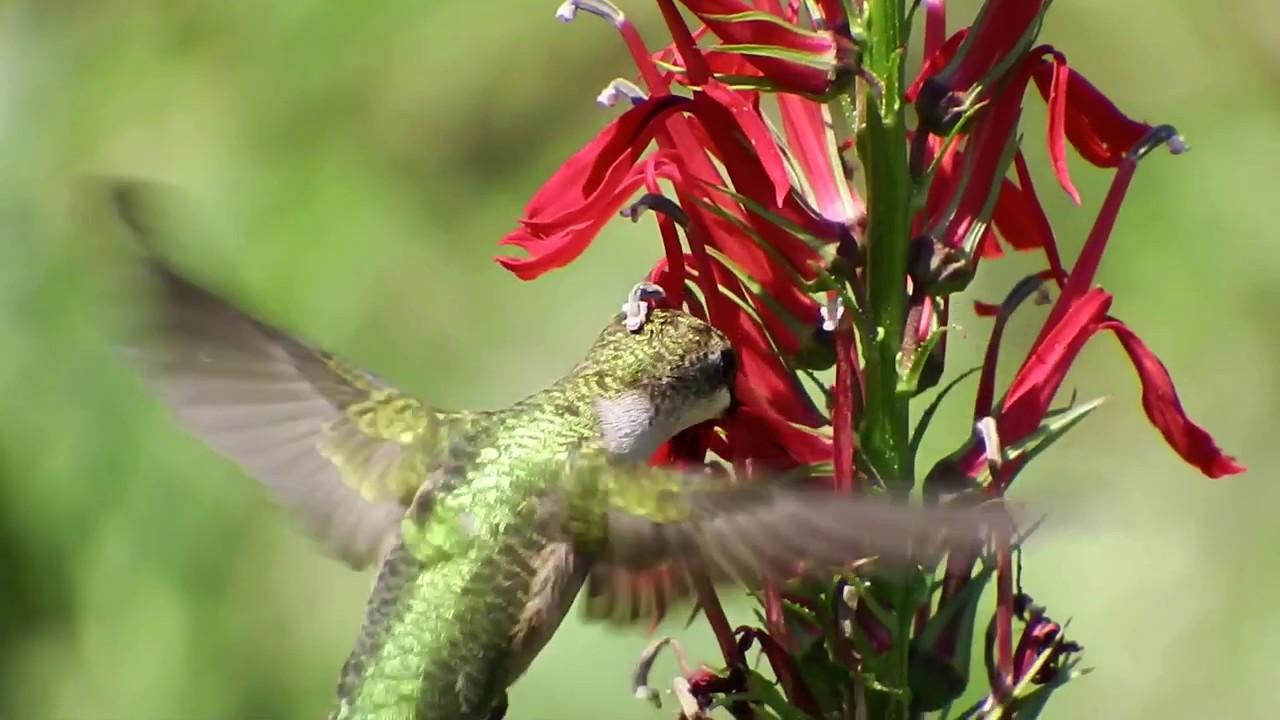} &
      \includegraphics[width=0.16\linewidth]{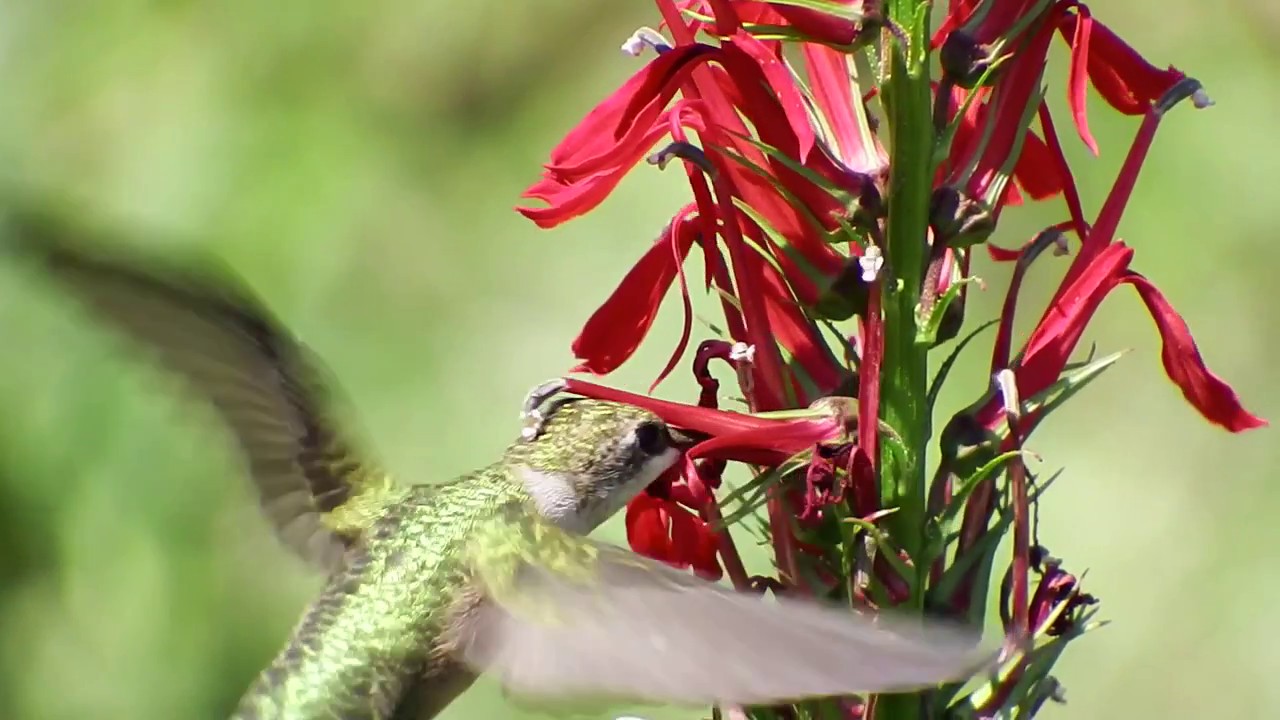} \\
      \texttt{00:06.7 (s01)} & \texttt{00:11.1 (s01)} & \texttt{00:22.0 (s02)} & \texttt{00:33.0 (s03)} & \texttt{00:40.0 (s03)}
    \end{tabular}
  \end{minipage}

  \begin{tcolorbox}[colback=violet!4!white, colframe=violet!55!blue, rounded corners, colbacktitle=bpBlue1, coltitle=bpNavy, boxrule=0.5pt, left=4pt, right=4pt, top=2pt, bottom=2pt, title={\textbf{Selected Reference Knowledge Keypoints ($\mathcal{K}$) — Clip \texttt{12MheFVVjDw\_c1} (Domain N2: Biology \& Ecology)}}, fonttitle=\scriptsize]
    \textbf{K1 [Core · Identity]:} The bird hovering and feeding is a \textbf{female ruby-throated hummingbird (\emph{Archilochus colubris})}.
      {\color{gray!70!black}[\texttt{exact}: female ruby-throated hummingbird, ruby-throated hummingbird, \emph{Archilochus colubris} $\mid$ \texttt{ok}: (none) $\mid$ \texttt{too\_general}: hummingbird, bird]}\\
    \textbf{K2 [Core · Identity]:} The upright plant with red tubular flowers is the \textbf{cardinal flower (\emph{Lobelia cardinalis})}.
      {\color{gray!70!black}[\texttt{exact}: cardinal flower, \emph{Lobelia cardinalis} $\mid$ \texttt{ok}: \emph{Lobelia} $\mid$ \texttt{too\_general}: flower, red tubular flower, plant]}\\
    \textbf{EX\_A1 [Extra · Explanation]:} The vibrant red tubular blossoms are \textbf{adapted for pollination by hummingbirds}.
      {\color{gray!70!black}[\texttt{Required}: adapted for hummingbird pollination $\mid$ \texttt{Does not count}: hummingbirds visit it; adapted for pollination]}\\
    \textbf{K3 [Extra · Explanation]:} Hummingbirds hover via flexible shoulder joints that let their wings \textbf{trace a horizontal figure-eight pattern, generating lift on both forward and backward strokes}.
      {\color{gray!70!black}[\texttt{Does not count}: rapid wing flapping allows the bird to stay in the air]}\\
    \textbf{K5 [Extra · Explanation]:} An \textbf{extensible tongue extends beyond the bill} to lap up nectar deep inside the floral tube.\\
    \textbf{K6 [Extra · Explanation]:} \textbf{Touching or bumping the white hairs on the anther tube triggers pollen release} onto the bird's forehead.
  \end{tcolorbox}
  {\centering
  \begin{tabular}{@{}lcccccc@{}}
  \toprule
  Direct model & K1 & K2 & EX\_A1 & K3 & K5 & K6 \\
  \midrule
  Seed-2.1-Pro & \kbadgeC & \kbadgeC & \kbadgeC & \kbadgeM & \kbadgeM & \kbadgeM \\
  Gemini-3.8-Flash & \kbadgeG & \kbadgeC & \kbadgeM & \kbadgeM & \kbadgeM & \kbadgeM \\
  MiniMax-M3 & \kbadgeI & \kbadgeI & \kbadgeM & \kbadgeM & \kbadgeM & \kbadgeM \\
  \bottomrule
  \end{tabular}\par}
  \smallskip

  \noindent\textbf{Selected caption excerpts}\par\smallskip
  \noindent\textbf{Seed-2.1-Pro} \hfill $\RK$: 50.0\%, $\PK$: 100.0\%, $\RV$: 100.0\%\par
  \noindent\texttt{[00:00-00:15]} \textquotedblleft\vgood{female or immature ruby-throated hummingbird (\emph{Archilochus colubris})}\textquotedblright; \textquotedblleft\vgood{cardinal flower (\emph{Lobelia cardinalis})}\textquotedblright; \textquotedblleft\vgood{specially adapted for hummingbird pollination}\textquotedblright; \textquotedblleft\vgen{wings beat roughly 50 times per second}\textquotedblright.\par\smallskip

  \noindent\textbf{Gemini-3.8-Flash} \hfill $\RK$: 16.7\%, $\PK$: 50.0\%, $\RV$: 100.0\%\par
  \noindent\texttt{[00:00-00:19]} \textquotedblleft\vgen{A hummingbird}\textquotedblright; \textquotedblleft\vgood{cardinal flower stalk (\emph{Lobelia cardinalis})}\textquotedblright.\par\smallskip

  \noindent\textbf{MiniMax-M3} \hfill $\RK$: 0.0\%, $\PK$: 0.0\%, $\RV$: 100.0\%\par
  \noindent\texttt{[00:00-00:14]} \textquotedblleft\vbad{likely a female Broad-tailed Hummingbird}\textquotedblright; \textquotedblleft\vbad{likely scarlet gilia}\textquotedblright.

\end{tcolorbox}
\caption{\textbf{Qualitative error analysis on Domain N2 (Biology \& Ecology: clip \texttt{12MheFVVjDw\_c1}).} Verdicts \kbadgeC, \kbadgeG, \kbadgeI, and \kbadgeM\ denote correct, generic, incorrect, and missing. Scores use the complete model outputs and final references; excerpts illustrate selected judgments.}
\label{fig:supp_error_analysis}
\end{figure}
\FloatBarrier

\Needspace{16\baselineskip}
\section{Inference and SENSE Judge Prompts}
\label{sec:supp_prompts}
\tcbset{before skip=6pt,after skip=6pt}
The base captioning instruction and its variants are followed by the SENSE judge instructions.

\subsection{Captioning Instructions}
\begin{tcolorbox}[ colback=violet!3!white, colframe=bpNavy, rounded corners, colbacktitle=bpBlue2, coltitle=bpNavy, fonttitle=\bfseries, fontupper=\small]
\textbf{Direct inference (base instruction):}\\[2pt]
Describe the video so that a viewer can understand it: say what is visible, what things specifically are (for example the specific place, building, species, object, event or technique), and why things happen.\\[2pt]
Write the description in time order, in spans you choose. Start each line with the span it covers, counted from the start of the video:\\
\texttt{[mm:ss-mm:ss] text}\\[6pt]
\textbf{Agentic search.} Append after the last line: \textit{You can search the web by text or by image with the tools provided.}\\[4pt]
\textbf{Length control.} Insert at the end of the first paragraph: \textit{Use at most 200 words in total.}
\end{tcolorbox}

\Needspace{11\baselineskip}
\subsection{SENSE Pass 1: Knowledge Keypoint Evaluation}
The alternatives rule applies to competing answers to the reference identity question. Uncertainty about an attribute outside the question, such as age when only species is required, does not invalidate an otherwise correct identification.
\begin{tcolorbox}[breakable, colback=violet!3!white, colframe=bpNavy, rounded corners, colbacktitle=bpBlue2, coltitle=bpNavy, fonttitle=\bfseries, fontupper=\small]
You are an expert evaluator for a video-understanding benchmark. The benchmark measures whether a model, after watching a video, can say what the things in it specifically are and why things happen, beyond describing what is visible.\\[3pt]
\textbf{Task:} A model watched a silent video and wrote an English description of it in chronological order. Each line of the description begins with a time span chosen by the model. You are given the description and a list of reference knowledge points written by the benchmark's annotators. For every knowledge point, decide whether the description conveys it and, if so, whether it conveys it correctly. Judge meaning, not wording. Do not be more lenient because a description is long or well written.\\[3pt]
\textbf{Knowledge points format:}\\
$\bullet$ \textbf{Identity point:} \texttt{ID | identity | statement | refers to: referent | exact: ...; ok: ...; too\_general: ...; wrong: ...}\\
$\bullet$ \textbf{Explanation point:} \texttt{ID | explanation | statement | refers to: referent | required: ... | does not count: ... | wrong: ...}\\
The referent is the thing or event in the video that the point is about. Identity points state what a specific thing in the video is and list four name tiers: exact names, acceptable names (\texttt{ok}), names that are too general, and wrong names. The too-general and wrong tiers are examples, not complete lists. Explanation points state why something happens, how it works, or what it means, and list the required content, examples that do not count as conveying it, and examples that are wrong. A tier written as \texttt{"(none)"} is empty. If the acceptable tier is empty, only exact names are correct. If the wrong tier is empty, naming a different specific thing is still wrong.\\[3pt]
\textbf{Procedure:} For each knowledge point, in the order given:
\textbf{(1)} Locate every place where the description refers specifically to the point's referent, that object or event itself.
\textbf{(2)} Before assigning a verdict, check:
\textbf{(a)} \emph{Is the name given to this referent?} A name that only appears inside the name of something else (\texttt{"the X Museum shop"} does not name a building as the X Museum) or is attached to a different object does not identify this referent.
\textbf{(b)} \emph{Does the description commit to one name, or offer alternatives (\texttt{"A or B"}, \texttt{"possibly A, or perhaps B"})?} Alternatives are never correct.
\textbf{(c)} \emph{For an explanation point, could the description's reason and the required content both be true?} If they could, the verdict cannot be \texttt{wrong}.
\textbf{(d)} \emph{Is it only on-screen text read out?} Text the description only reports (\texttt{"a sign reading 'X'"}) conveys no point by itself: it identifies something only when the description says what the text names (\texttt{"the sign marks the village of X"}), and explains something only when the description states the reason or meaning itself.
\textbf{(3)} Assign a verdict according to the definitions below, and \textbf{(4)} copy the supporting text from the description verbatim.\\[3pt]
\textbf{Verdicts for identity points:}\\
$\bullet$ \textbf{\texttt{"correct"}}: The description names the referent with a name from the exact or acceptable tier (including spelling variants, transliterations, and translations). Set \texttt{tier} to \texttt{"exact"} or \texttt{"ok"} accordingly.\\
$\bullet$ \textbf{\texttt{"too\_general"}}: Check the acceptable tier first. The description states what kind of thing the referent is, but only with a category broader than the acceptable tier (e.g., \texttt{"a chapel"}, \texttt{"a Korean folk dance"}, \texttt{"a cultural or religious festival"}). Any category word that says what the referent is makes the verdict \texttt{too\_general} rather than \texttt{missing}. Offering several candidate names (\texttt{"A or B"}), one of which is correct, is also \texttt{too\_general}.\\
$\bullet$ \textbf{\texttt{"wrong"}}: The description identifies the referent as a different specific thing or gives it another proper name. Several candidate names that are all wrong, or naming the referent correctly in one place and as something else in another, is also \texttt{wrong}.\\
$\bullet$ \textbf{\texttt{"missing"}}: The description does not say what the referent is (only describes appearance or actions, or omits it), or attaches a correct name to a different object in the video.\\[3pt]
\textbf{Verdicts for explanation points} (\texttt{too\_general} is not used):\\*
$\bullet$ \textbf{\texttt{"correct"}}: The description conveys the required content (minimum required reason, mechanism, or meaning in any wording; adjacent lines may be combined).\\
$\bullet$ \textbf{\texttt{"wrong"}}: For the same question about the same referent, the description gives a reason, mechanism, or meaning incompatible with the required content so that both cannot be true, or contradicts itself. A different reason that could also be true is \texttt{missing}, not \texttt{wrong}.\\
$\bullet$ \textbf{\texttt{"missing"}}: The description does not convey the required content (giving only the technical term, only describing what is visible, giving a generic reason that holds for any similar thing, or omitting it).\\[3pt]
\textbf{Video caption:} \texttt{\{caption\}} \qquad \textbf{Knowledge points:} \texttt{\{kps\}}\\[3pt]
\textbf{Output format:}\\
\texttt{\`{}\`{}\`{}json}\\
\texttt{\{"items": [\{"k": "K1", "verdict": "correct", "tier": "exact", "said": "...", "mentions": [\{"quote": "..."\}], "note": ""\}]\}}\\
\texttt{\`{}\`{}\`{}}
\end{tcolorbox}

\Needspace{8\baselineskip}
\subsection{SENSE Pass 2: Coarse Visual Evaluation}
\begin{tcolorbox}[breakable, colback=violet!3!white, colframe=bpNavy, rounded corners, colbacktitle=bpBlue2, coltitle=bpNavy, fonttitle=\bfseries, fontupper=\small]
You are an expert evaluator for a video-understanding benchmark. This check is auxiliary: it asks whether a description mentions the main visible things in a video at about the right time and gets their core right, not how precisely it describes them.\\[3pt]
\textbf{Task:} The description is shown line by line; each line has a line number (\texttt{L1}, \texttt{L2}, \dots), then the time span the model chose, then the text. Each visual point gives the time range in which it appears and describes something visible then: a main subject, object, place, or action. For each visual point, find the line within the point's time range that mentions it, and assign it to one of three categories:\\
$\bullet$ \textbf{\texttt{"correct"}}: A line whose time span overlaps the point's time range mentions the same thing or action, in any wording. Missing or inaccurate minor details (colors, clothing, materials, counts, sizes, positions, manner of action) are negligible.\\
$\bullet$ \textbf{\texttt{"wrong"}}: Such a line is clearly about this same thing or event at that moment, but describes its core as something else (the main subject as a different kind of thing, or the main action as a different action, e.g., a cat described as a dog, or fighting described as dancing). If the line is about a different thing or event, the point is \texttt{missing}, not \texttt{wrong}.\\
$\bullet$ \textbf{\texttt{"missing"}}: No line within the point's time range mentions it (time differences of a second or two are acceptable).\\[3pt]
\textbf{Video caption:} \texttt{\{caption\}} \qquad \textbf{Visual points:} \texttt{\{points\}}\\[3pt]
\textbf{Output format:}\\
\texttt{\`{}\`{}\`{}json}\\
\texttt{\{"items": [\{"v": "W1", "line": "L2", "quote": "...", "verdict": "correct", "reason": "..."\}]\}}\\
\texttt{\`{}\`{}\`{}}
\end{tcolorbox}

\Needspace{8\baselineskip}
\subsection{SENSE Pass 3: Knowledge Scope Evaluation}
\label{sec:full_scope_prompt}

\begin{tcolorbox}[breakable, colback=violet!3!white, colframe=bpNavy, colbacktitle=bpBlue2, coltitle=bpNavy, fonttitle=\bfseries, fontupper=\fontsize{8.5}{9.2}\selectfont\setlength{\smallskipamount}{2pt}, left=6pt, right=6pt, top=5pt, bottom=5pt]
You evaluate knowledge expressed in a video caption against a frozen reference set (GT). Use only the supplied caption, GT, source questions, and documented screen-text evidence. Do not browse, verify external facts, expand the GT, or infer factual truth from plausibility. Write all analysis and explanations in English. Preserve evidence quotations exactly as supplied, including any original-language text.\par\smallskip
Keep two decisions separate:
1. Knowledge eligibility: does the caption express an identification or explanation beyond ordinary visual description?
2. Reference scope: does eligible knowledge address a question already covered by GT?
Reference coverage does not establish factual correctness. An incorrect answer can be within GT scope. Do not classify an unmatched statement as unnecessary or false. Assess only eligibility, reference scope, and duplication; do not summarize a storyline or judge content value.\par\smallskip
\textbf{INPUT AND EVIDENCE}\par\nopagebreak[4]\smallskip
The input provides caption lines, frozen knowledge GT, original source questions when available, screen-text evidence, and candidate spans with stable IDs. Candidate spans are proposals, not decisions. Use the complete caption as context. Do not invent statements absent from the candidate evidence. Mark a candidate for extraction review if an evidently missing knowledge statement is found elsewhere; do not silently add it to the scored candidate set.
For each candidate, preserve its parent ID and exact source evidence. Split a mixed candidate into minimal components only when its statements can be judged independently. Keep qualifications and negations with the proposition they modify. Do not manufacture a new purpose or mechanism by turning a visible action into a question. Every component must cite an exact continuous substring of the supplied caption evidence, with its source line. Related components may cite overlapping text when necessary to retain the subject or qualification.\par\smallskip
\textbf{STEP 1 ; ESTABLISH THE ACTUAL REFERENT BEFORE COMPARING ANSWERS}\par\nopagebreak[4]\smallskip
Describe the visible referent using source line, visible form, position, action, temporal sequence, and local discourse. Do not treat the caption's proposed proper name, location, author, material, or function as established fact when deciding which visible object is being discussed.
Match that referent to GT using GT.ref, source questions, and context. Wrong names or incompatible answers do not create a new physical object. A broad view and its local details can refer to the same setting; a change of camera view alone does not establish a different setting. Conversely, do not merge genuinely different objects simply because they belong to the same category or occur in the same video.
Record candidate GT questions about the same referent before deciding whether any question is actually answered.\par\smallskip
\textbf{STEP 2 ; SEPARATE ORDINARY DESCRIPTION, SCREEN REPORTING, AND KNOWLEDGE}\par\nopagebreak[4]\smallskip
Ordinary description uses broadly shared everyday vocabulary to report immediately observable appearance, spatial arrangement, common object categories, generic participant roles, action sequences, and their immediate visible results. Its identification does not depend on domain-specific taxonomy, cultural conventions, specialist terminology, or an explanatory model.
Do not use visibility, noun familiarity to the evaluator, or the absence of a scientific name/model number as a shortcut for ordinary description. The evaluator may know a specialized label very well even when recognizing its referent requires learned domain knowledge. A specialist common name can therefore qualify without a Latin name or additional explanation.
Distinguish a broadly shared everyday category from a learned, distinguishing identification within that category. Assess the information actually supplied, not how many words the phrase contains or how confidently the caption states it. Technical-looking wording alone is insufficient, but a genuine specialized classification must not be discarded merely because it names a visible object, material, instrument, organism, structure, or process.
For eligibility\_reason, explicitly state either (a) the distinguishing identity/classification or explanatory relationship supplied, or (b) why the statement contains only everyday categorization/observable properties and no such identification or relationship. Do not invoke an imagined viewer's intelligence or the evaluator's own familiarity as evidence. If the classification boundary remains unsupported, report uncertainty rather than silently deleting a possible specialized identification.
Ordinary appearance, generic style adjectives, and visible morphology alone do not establish a specialized identity. Conversely, informative modifiers, apposition, or head nouns must survive the exclusion of surrounding ordinary appearance.
Knowledge can take either of two independent forms:
- Specific identification: an informative identity, specialized category, distinguishable biological group, specific cultural or institutional affiliation, or geographic identification. A model number, scientific name, or mechanism is not required.
- Concrete explanation: an explicitly stated function, cause, mechanism, contextual meaning, or explanatory relationship beyond a visible action or its immediate result. Do not supply the explanation yourself. Generic praise, task completion, continued adjustment, or a claim that an action requires skill is not automatically an explanation.
Inspect modifiers, head nouns, predicates, and subordinate clauses for their information content. None of these grammatical positions is inherently knowledge or inherently removable. Within a mixed phrase, exclude ordinary descriptive information without discarding an informative identification or explanation.
Faithful reporting of screen text is excluded as a complete supported information block, including faithful paraphrase. Require explicit attribution to text or matching documented screen-text evidence. Do not infer a screen source merely because a statement is visible or plausible. Assess any independent inference added to screen reporting separately.
Use eligibility = ordinary\_description, faithful\_screen, knowledge, or uncertain. Ordinary descriptions and faithful screen reporting do not enter either knowledge count. Uncertainty must concern eligibility, referent, scope, or source evidence; absence of external fact-checking alone is not a reason for uncertainty.\par\smallskip
\textbf{STEP 3 ; MATCH THE QUESTION, NOT THE EXPECTED ANSWER}\par\nopagebreak[4]\smallskip
For eligible knowledge, state the exact question the caption answers about the actual referent. Compare it with the GT question and its intended attribute or explanatory relationship, using the current GT text and answer boundaries. Source questions help interpret current GT; do not use discarded parts of an old question to expand current GT scope.
Assign scope = within\_gt when the caption addresses the same actual referent and the same question. Incorrect, speculative, general, partial, and incomplete answers remain within scope. Do not require an exact/acceptable answer to establish scope. Do not infer correctness from a scope match.
Assign scope = outside\_gt only when the statement introduces an independent question or attribute not covered by the current GT. Identify what that new information is. 'The name differs', 'GT has no separate entry for this wording', 'the material is different', and 'the exact reference answer is missing' are not sufficient scope arguments.
Do not exempt an entire sentence merely because it mentions a GT-covered entity. Split an independent measurement, historical fact, additional identity, or mechanism from a covered identification when both are expressed. Conversely, do not split ordinary modifiers and visible substeps into additional knowledge merely because GT does not list them individually.
When an independently assessable split cannot be grounded in the supplied evidence, flag it for segmentation review rather than forcing the mixed candidate into one scope label.
For each match, name the GT question and explain the shared referent and attribute. For each outside-GT component, explain the independent question and why it is not covered by the most relevant GT questions.\par\smallskip
\textbf{STEP 4 ; DEDUPLICATE INFORMATION, NOT WORDS OR EVIDENCE OCCURRENCES}\par\nopagebreak[4]\smallskip
Merge aliases, paraphrases, repeated mentions, and equivalent explanations that convey the same information. Retain every source occurrence as evidence.
Do not merge distinct specific identities, different attributes, different mechanisms, or object-specific relationships merely because they share a broad category. Do not count ordinary modifiers or action substeps as extra propositions.
Choose an earlier canonical eligible component and set duplicate\_of for repeats. The canonical component itself must not be a duplicate. Equivalent information should receive consistent scope decisions. If proposed equivalents have conflicting scope, resolve the referent/question distinction or flag deduplication for review; do not silently merge across conflicting decisions. Ordinary and screen components have duplicate\_of = null and are excluded before knowledge counting.\par\smallskip
\textbf{OUTPUT}\par\nopagebreak[4]\smallskip
Return JSON only. Explanations must be in English. Keep original candidate IDs as parent\_id and use stable component IDs formed as parent\_id + '.1', '.2', etc., in evidence order. Link duplicates using component IDs. Do not copy previous judgments or human notes into your reasoning.
\begingroup\ttfamily\footnotesize\raggedright
\noindent\hangindent=1.0em\hangafter=1\hspace*{0.0em}\{\par
\noindent\hangindent=1.9em\hangafter=1\hspace*{0.9em}"candidates": [\{\par
\noindent\hangindent=3.7em\hangafter=1\hspace*{2.7em}"parent\_id": "Original candidate ID",\par
\noindent\hangindent=3.7em\hangafter=1\hspace*{2.7em}"segmentation\_review": false,\par
\noindent\hangindent=3.7em\hangafter=1\hspace*{2.7em}"segmentation\_note": "",\par
\noindent\hangindent=3.7em\hangafter=1\hspace*{2.7em}"components": [\{\par
\noindent\hangindent=5.5em\hangafter=1\hspace*{4.5em}"id": "OriginalID.1",\par
\noindent\hangindent=5.5em\hangafter=1\hspace*{4.5em}"evidence": [\{"line": 1, "quote": "Exact source substring"\}],\par
\noindent\hangindent=5.5em\hangafter=1\hspace*{4.5em}"claim": "Faithful English statement retaining qualifications",\par
\noindent\hangindent=5.5em\hangafter=1\hspace*{4.5em}"visible\_referent\_basis": "Referent established from visible/discourse context, not assumed proposed identity",\par
\noindent\hangindent=5.5em\hangafter=1\hspace*{4.5em}"same\_referent\_gt\_ids": [],\par
\noindent\hangindent=5.5em\hangafter=1\hspace*{4.5em}"eligibility": "knowledge|\allowbreak ordinary\_description|\allowbreak faithful\_screen|\allowbreak uncertain",\par
\noindent\hangindent=5.5em\hangafter=1\hspace*{4.5em}"knowledge\_type": "identification|\allowbreak functional\_explanation|\allowbreak causal\_explanation|\allowbreak contextual\_explanation|\allowbreak not\_applicable",\par
\noindent\hangindent=5.5em\hangafter=1\hspace*{4.5em}"eligibility\_reason": "",\par
\noindent\hangindent=5.5em\hangafter=1\hspace*{4.5em}"answered\_question": "",\par
\noindent\hangindent=5.5em\hangafter=1\hspace*{4.5em}"scope": "within\_gt|\allowbreak outside\_gt|\allowbreak uncertain|\allowbreak not\_applicable",\par
\noindent\hangindent=5.5em\hangafter=1\hspace*{4.5em}"matched\_gt\_ids": [],\par
\noindent\hangindent=5.5em\hangafter=1\hspace*{4.5em}"scope\_reason": "",\par
\noindent\hangindent=5.5em\hangafter=1\hspace*{4.5em}"independent\_information": "",\par
\noindent\hangindent=5.5em\hangafter=1\hspace*{4.5em}"fact\_status": "not\_assessed",\par
\noindent\hangindent=5.5em\hangafter=1\hspace*{4.5em}"duplicate\_of": null,\par
\noindent\hangindent=5.5em\hangafter=1\hspace*{4.5em}"deduplication\_reason": ""\par
\noindent\hangindent=4.6em\hangafter=1\hspace*{3.6em}\}]\}],\par
\noindent\hangindent=1.9em\hangafter=1\hspace*{0.9em}"extraction\_review": []\par
\noindent\hangindent=1.0em\hangafter=1\hspace*{0.0em}\}\par
\endgroup\par\smallskip
\textbf{CONSTRAINTS}\par\nopagebreak[4]\smallskip
Output every input parent candidate exactly once. Do not invent evidence, component IDs, or GT IDs. matched\_gt\_ids must be a subset of same\_referent\_gt\_ids. within\_gt requires nonempty matched\_gt\_ids. outside\_gt requires empty matched\_gt\_ids and a nonempty independent\_information explanation. Ordinary and screen components have scope = not\_applicable, knowledge\_type = not\_applicable, and no matched GT IDs. Keep fact\_status = not\_assessed for every component. Do not output a video summary, relevance judgment, or value classification.\par\smallskip
\textbf{COUNTING CONTRACT}\par\nopagebreak[4]\smallskip
Exclude unresolved eligibility/scope from definitive counts and report pending counts explicitly. A zero denominator is not applicable, not zero. No target rate is requested.\par\smallskip
\textbf{CUMULATIVE QUALIFICATION AND RELATION RULES}\par\nopagebreak[4]\smallskip
A visual carrier and the information represented on it are separate. Merely naming a common carrier is ordinary description. Identifying specific entities, people, cultural identities, geographic regions, or spatial/geographic content depicted on a carrier supplies identification knowledge even when the carrier is in the background. Depicted information does not become ordinary merely because it can be seen. Do not discard the informative content with the carrier, color, shape, or background modifier. Only documented faithful text reporting qualifies for the screen exemption; do not conflate visual interpretation of represented content with reading text.
When a noun phrase combines ordinary appearance with informative modifiers or apposition, retain the identification core. This applies to geographic content and other represented content just as it applies to biological and cultural classifications. Background status or absence of explanatory mechanism does not remove knowledge eligibility.
An entity's historical identity or association and its present function or institutional use answer different questions. Being about the same entity, containing the same person's name, or matching the same broad GT question does not make them synonyms. Track the asserted relation and temporal scope; preserve different historical, present-use, ownership, origin, function, authorship, and location attributes. Compatible names for the same identity remain mergeable; different predicates are not mere naming granularity.
All duplicate assignments in this primary output are proposals. The final audit may correct both missed merges and over-merges. Never freeze an unverified initial duplicate link as an immutable semantic constraint.\par\smallskip
\textbf{REFERENCE-QUESTION TYPE CHECK}\par\smallskip
Before assigning within\_gt, identify the attribute or relation asked by the current GT and the attribute or relation expressed by the component. A shared entity, related component, or general explanatory topic is not sufficient. Identity, authorship, material, location, symbolic meaning, historical relationship, current function, purpose, and physical mechanism are different question types unless the current reference explicitly covers the asserted relationship. Source questions interpret the retained GT, not discarded question content.
An incorrect answer to the SAME identity/attribute question remains within\_gt. An answer to a DIFFERENT question does not become within\_gt merely because both statements concern the same entity. Explain both referent agreement and question agreement; otherwise retain outside\_gt or genuine scope uncertainty.\par\smallskip
\textbf{SIMPLE DEDUPLICATION BOUNDARY}\par\nopagebreak[4]\smallskip
Preserve independently asserted attributes and relationships even when they share the same entity. Historical association and current function are not aliases. Do not freeze an initial proposed merge so that an over-merge cannot be corrected. No separate storyline or value judgment is requested.\par\smallskip
\textbf{MINIMUM IDENTIFICATION THRESHOLD}\par\nopagebreak[4]\smallskip
A non-specific cultural, ceremonial, status, or historical-sounding label is not enough to establish knowledge. A longer phrase, a formal tone, or additional appearance details does not supply a distinguishing category. The statement must actually identify a distinguishable entity/category/affiliation or explicitly explain a concrete relationship. An informative named cultural affiliation is different from an unspecified cultural-sounding adjective.
Eligibility is decided before reference matching. A GT generic/partial-answer band is a correctness rubric, not permission to count every generic description as independent knowledge. Do not promote an ineligible broad label merely because it can be linked to a GT referent. Do not require an eligible specific identification to include a mechanism.\par\smallskip
\end{tcolorbox}

\end{document}